%% file: main.tex
\documentclass{article}

\input{preamble.tex}
\input{macro.tex}

\newcommand{\papertitle}{Scaling by Stacking: From Repository History to ML System Design Tasks}
\newcommand{\papershorttitle}{Scaling by Stacking: From Repository History to ML System Design Tasks}
\newcommand{\paperauthors}{%
  \begin{icmlauthorlist}
    \icmlauthor{Yuqi Mai}{cornell}
    \icmlauthor{Zihan Zhao}{uva}
    \icmlauthor{Bohan Cui}{epfl}
    \icmlauthor{Haiying Shen}{uva}
    \icmlauthor{Zhuangzhuang Zhou}{msr}
    \icmlauthor{Yanqi Zhang}{msr}
  \end{icmlauthorlist}
  \icmlaffiliation{cornell}{Cornell University}
  \icmlaffiliation{uva}{University of Virginia}
  \icmlaffiliation{epfl}{EPFL}
  \icmlaffiliation{msr}{Microsoft Research}
}

\icmltitlerunning{\papershorttitle}

\begin{document}

  \twocolumn[%
    \icmltitle{\papertitle}%
    \paperauthors
    \vskip 0.3in
  ]%
  \printAffiliationsAndNotice{}%
  \input{sections/abstract.tex}
\input{sections/intro.tex}
\input{sections/background.tex}
\input{sections/construction.tex}
\input{sections/benchmark.tex}
\input{sections/eval.tex}
\input{sections/discussion.tex}
\input{sections/conclusion.tex}

\wlog{}

\input{main.bbl}
\clearpage
\onecolumn
\raggedbottom
\appendix
\input{sections/appendix_benchmark_statistics.tex}
\clearpage
\input{sections/appendix_cases.tex}

\clearpage
\input{sections/appendix_specification.tex}
\clearpage
\input{sections/appendix_stack_cases.tex}

\end{document}

%% file: macro.tex
\makeatletter
\newcommand{\mypara}{%
  \@startsection{paragraph}{4}{\z@}{0.15ex plus 0.1ex}{-0.5em}{\normalsize\bfseries}%
}
\makeatother

\input{eval_macros.tex}

%% file: eval_macros.tex
\newcommand{\CaseCPUOffloadingAssembledTests}{22}
\newcommand{\CaseCPUOffloadingSpecificationTests}{9}
\newcommand{\CaseCPUOffloadingDivergenceTests}{13}
\newcommand{\CaseCPUOffloadingCorrectnessTests}{13}
\newcommand{\CaseCPUOffloadingPerformanceTests}{9}
\newcommand{\CaseCPUOffloadingReferencePassedTests}{22}
\newcommand{\CaseCPUOffloadingRetainedTests}{19}
\newcommand{\CaseCPUOffloadingUnsoundTests}{2}
\newcommand{\CorpusVLLMAllFinalFeatures}{901}
\newcommand{\CorpusVLLMMemberPRCountPerFinalFeatureMean}{2.79}
\newcommand{\CorpusVLLMHistoricalPRAddedAndDeletedLineCountSummedPerFinalFeatureMean}{1,845.46}
\newcommand{\CorpusVLLMDistinctPRsInDiscoveryStream}{12,535}
\newcommand{\CorpusVLLMAllSubstantivePRsInDiscoveryStream}{3,359}
\newcommand{\CorpusSGLangAllFinalFeatures}{915}
\newcommand{\CorpusSGLangMemberPRCountPerFinalFeatureMean}{1.87}
\newcommand{\CorpusSGLangHistoricalPRAddedAndDeletedLineCountSummedPerFinalFeatureMean}{1,427.53}
\newcommand{\CorpusSGLangDistinctPRsInDiscoveryStream}{10,823}
\newcommand{\CorpusSGLangAllSubstantivePRsInDiscoveryStream}{2,861}
\newcommand{\CorpusDeepSpeedAllFinalFeatures}{127}
\newcommand{\CorpusDeepSpeedDistinctPRsInDiscoveryStream}{2,241}
\newcommand{\CorpusDeepSpeedAllSubstantivePRsInDiscoveryStream}{600}
\newcommand{\CorpusOverallAllFinalFeatures}{1,943}
\newcommand{\CorpusOverallFinalFeaturesWithMultiplePRsAsPercentOfAllFinalFeatures}{45.03\%}
\newcommand{\EvalDeepSpeedDistinctChangedFilePathCountAcrossMemberPRsPerIncludedComparisonTaskMean}{14.72}
\newcommand{\EvalDeepSpeedHistoricalPRAddedAndDeletedLineCountSummedPerIncludedComparisonTaskMean}{1,679.22}
\newcommand{\EvalDeepSpeedMemberPRCountPerIncludedComparisonTaskMean}{3.17}
\newcommand{\EvalDeepSpeedNumberOfIncludedComparisonTasks}{18}
\newcommand{\EvalDeepSpeedRetainedScoringSuiteTestIDCountPerIncludedComparisonTaskMean}{12.61}
\newcommand{\EvalOverallCodexGptFivePointFiveReasoningEffortXhighRunOneALTScorePerIncludedComparisonTaskMeanAsPercentWithoutPercentSymbolForTable}{34.11}
\newcommand{\EvalOverallCodexGptFivePointFiveReasoningEffortXhighRunOneCostInUSDPerIncludedComparisonTaskMeanWithoutCurrencySymbolForTable}{25.52}
\newcommand{\EvalOverallCodexGptFivePointFiveReasoningEffortXhighRunOneIncludedComparisonTasksPassingAllRetainedCorrectnessTestsAsPercentOfIncludedComparisonTasksWithRetainedCorrectnessTestsWithoutPercentSymbolForTable}{41.40}
\newcommand{\EvalOverallCodexGptFivePointFiveReasoningEffortXhighRunOneInputTokenCountPerIncludedComparisonTaskMeanInMillionsForTable}{17.47}
\newcommand{\EvalOverallCodexGptFivePointFiveReasoningEffortXhighRunOneLLMRequestCountPerIncludedComparisonTaskMeanForTable}{124.3}
\newcommand{\EvalOverallCodexGptFivePointFiveReasoningEffortXhighRunOneNumberOfIncludedComparisonTasksInMeanPerformanceScoreConditionalOnFullCorrectnessDenominator}{76}
\newcommand{\EvalOverallCodexGptFivePointFiveReasoningEffortXhighRunOneOutputTokenCountPerIncludedComparisonTaskMeanInThousandsForTable}{65.3}
\newcommand{\EvalOverallCodexGptFivePointFiveReasoningEffortXhighRunOneRetainedPerformanceScorePerIncludedComparisonTaskPassingAllRetainedCorrectnessTestsAndHavingRetainedPerformanceTestsMeanAsPercentWithoutPercentSymbolForTable}{82.17}
\newcommand{\EvalOverallCodexGptFivePointSixSolReasoningEffortMaxRunOneALTScorePerIncludedComparisonTaskMeanAsPercentWithoutPercentSymbolForTable}{37.55}
\newcommand{\EvalOverallCodexGptFivePointSixSolReasoningEffortMaxRunOneCostInUSDPerIncludedComparisonTaskMeanWithoutCurrencySymbolForTable}{61.52}
\newcommand{\EvalOverallCodexGptFivePointSixSolReasoningEffortMaxRunOneIncludedComparisonTasksPassingAllRetainedCorrectnessTestsAsPercentOfIncludedComparisonTasksWithRetainedCorrectnessTestsWithoutPercentSymbolForTable}{45.16}
\newcommand{\EvalOverallCodexGptFivePointSixSolReasoningEffortMaxRunOneInputTokenCountPerIncludedComparisonTaskMeanInMillionsForTable}{50.86}
\newcommand{\EvalOverallCodexGptFivePointSixSolReasoningEffortMaxRunOneLLMRequestCountPerIncludedComparisonTaskMeanForTable}{229.7}
\newcommand{\EvalOverallCodexGptFivePointSixSolReasoningEffortMaxRunOneOutputTokenCountPerIncludedComparisonTaskMeanInThousandsForTable}{91.7}
\newcommand{\EvalOverallCodexGptFivePointSixSolReasoningEffortMaxRunOneRetainedPerformanceScorePerIncludedComparisonTaskPassingAllRetainedCorrectnessTestsAndHavingRetainedPerformanceTestsMeanAsPercentWithoutPercentSymbolForTable}{83.14}
\newcommand{\EvalOverallCopilotGptFivePointSixSolReasoningEffortMaxRunOneALTScorePerIncludedComparisonTaskMeanAsPercentWithoutPercentSymbolForTable}{42.73}
\newcommand{\EvalOverallCopilotGptFivePointSixSolReasoningEffortMaxRunOneCostInUSDPerIncludedComparisonTaskMeanWithoutCurrencySymbolForTable}{65.96}
\newcommand{\EvalOverallCopilotGptFivePointSixSolReasoningEffortMaxRunOneIncludedComparisonTasksPassingAllRetainedCorrectnessTestsAsPercentOfIncludedComparisonTasksWithRetainedCorrectnessTestsWithoutPercentSymbolForTable}{51.61}
\newcommand{\EvalOverallCopilotGptFivePointSixSolReasoningEffortMaxRunOneInputTokenCountPerIncludedComparisonTaskMeanInMillionsForTable}{54.71}
\newcommand{\EvalOverallCopilotGptFivePointSixSolReasoningEffortMaxRunOneLLMRequestCountPerIncludedComparisonTaskMeanForTable}{649.2}
\newcommand{\EvalOverallCopilotGptFivePointSixSolReasoningEffortMaxRunOneOutputTokenCountPerIncludedComparisonTaskMeanInThousandsForTable}{320.2}
\newcommand{\EvalOverallCopilotGptFivePointSixSolReasoningEffortMaxRunOneRetainedPerformanceScorePerIncludedComparisonTaskPassingAllRetainedCorrectnessTestsAndHavingRetainedPerformanceTestsMeanAsPercentWithoutPercentSymbolForTable}{82.61}
\newcommand{\EvalOverallCopilotGptSixPointOneSolReasoningEffortMaxRunOneALTScorePerIncludedComparisonTaskMeanAsPercent}{49.42\%}
\newcommand{\EvalOverallCopilotGptSixPointOneSolReasoningEffortMaxRunOneALTScorePerIncludedComparisonTaskMeanAsPercentWithoutPercentSymbolForTable}{49.42}
\newcommand{\EvalOverallCopilotGptSixPointOneSolReasoningEffortMaxRunOneCostInUSDPerIncludedComparisonTaskMeanWithoutCurrencySymbolForTable}{5.12}
\newcommand{\EvalOverallCopilotGptSixPointOneSolReasoningEffortMaxRunOneIncludedComparisonTasksPassingAllRetainedCorrectnessTestsAsPercentOfIncludedComparisonTasksWithRetainedCorrectnessTests}{58.60\%}
\newcommand{\EvalOverallCopilotGptSixPointOneSolReasoningEffortMaxRunOneIncludedComparisonTasksPassingAllRetainedCorrectnessTestsAsPercentOfIncludedComparisonTasksWithRetainedCorrectnessTestsWithoutPercentSymbolForTable}{58.60}
\newcommand{\EvalOverallCopilotGptSixPointOneSolReasoningEffortMaxRunOneInputTokenCountPerIncludedComparisonTaskMeanInMillionsForTable}{15.07}
\newcommand{\EvalOverallCopilotGptSixPointOneSolReasoningEffortMaxRunOneLLMRequestCountPerIncludedComparisonTaskMeanForTable}{74.9}
\newcommand{\EvalOverallCopilotGptSixPointOneSolReasoningEffortMaxRunOneNumberOfIncludedComparisonTasksInMeanPerformanceScoreConditionalOnFullCorrectnessDenominator}{109}
\newcommand{\EvalOverallCopilotGptSixPointOneSolReasoningEffortMaxRunOneOutputTokenCountPerIncludedComparisonTaskMeanInThousandsForTable}{154.7}
\newcommand{\EvalOverallCopilotGptSixPointOneSolReasoningEffortMaxRunOneRetainedPerformanceScorePerIncludedComparisonTaskPassingAllRetainedCorrectnessTestsAndHavingRetainedPerformanceTestsMeanAsPercentWithoutPercentSymbolForTable}{84.34}
\newcommand{\EvalOverallCopilotGptSixSolReasoningEffortMaxRunOneALTScorePerIncludedComparisonTaskMeanAsPercent}{46.26\%}
\newcommand{\EvalOverallCopilotGptSixSolReasoningEffortMaxRunOneALTScorePerIncludedComparisonTaskMeanAsPercentWithoutPercentSymbolForTable}{46.26}
\newcommand{\EvalOverallCopilotGptSixSolReasoningEffortMaxRunOneCostInUSDPerIncludedComparisonTaskMeanWithoutCurrencySymbolForTable}{9.87}
\newcommand{\EvalOverallCopilotGptSixSolReasoningEffortMaxRunOneIncludedComparisonTasksPassingAllRetainedCorrectnessTestsAsPercentOfIncludedComparisonTasksWithRetainedCorrectnessTestsWithoutPercentSymbolForTable}{55.38}
\newcommand{\EvalOverallCopilotGptSixSolReasoningEffortMaxRunOneInputTokenCountPerIncludedComparisonTaskMeanInMillionsForTable}{27.00}
\newcommand{\EvalOverallCopilotGptSixSolReasoningEffortMaxRunOneLLMRequestCountPerIncludedComparisonTaskMeanForTable}{148.6}
\newcommand{\EvalOverallCopilotGptSixSolReasoningEffortMaxRunOneOutputTokenCountPerIncludedComparisonTaskMeanInThousandsForTable}{130.9}
\newcommand{\EvalOverallCopilotGptSixSolReasoningEffortMaxRunOneRetainedPerformanceScorePerIncludedComparisonTaskPassingAllRetainedCorrectnessTestsAndHavingRetainedPerformanceTestsMeanAsPercentWithoutPercentSymbolForTable}{83.54}
\newcommand{\EvalOverallCopilotGrokFourPointSixReasoningEffortXhighRunOneALTScorePerIncludedComparisonTaskMeanAsPercentWithoutPercentSymbolForTable}{38.88}
\newcommand{\EvalOverallCopilotGrokFourPointSixReasoningEffortXhighRunOneCostInUSDPerIncludedComparisonTaskMeanWithoutCurrencySymbolForTable}{13.56}
\newcommand{\EvalOverallCopilotGrokFourPointSixReasoningEffortXhighRunOneIncludedComparisonTasksPassingAllRetainedCorrectnessTestsAsPercentOfIncludedComparisonTasksWithRetainedCorrectnessTestsWithoutPercentSymbolForTable}{47.31}
\newcommand{\EvalOverallCopilotGrokFourPointSixReasoningEffortXhighRunOneInputTokenCountPerIncludedComparisonTaskMeanInMillionsForTable}{17.83}
\newcommand{\EvalOverallCopilotGrokFourPointSixReasoningEffortXhighRunOneLLMRequestCountPerIncludedComparisonTaskMeanForTable}{181.2}
\newcommand{\EvalOverallCopilotGrokFourPointSixReasoningEffortXhighRunOneOutputTokenCountPerIncludedComparisonTaskMeanInThousandsForTable}{144.6}
\newcommand{\EvalOverallCopilotGrokFourPointSixReasoningEffortXhighRunOneRetainedPerformanceScorePerIncludedComparisonTaskPassingAllRetainedCorrectnessTestsAndHavingRetainedPerformanceTestsMeanAsPercentWithoutPercentSymbolForTable}{82.17}
\newcommand{\EvalOverallDistinctChangedFilePathCountAcrossMemberPRsPerIncludedComparisonTaskMean}{25.47}
\newcommand{\EvalOverallHistoricalPRAddedAndDeletedLineCountSummedPerIncludedComparisonTaskMean}{2,975.11}
\newcommand{\EvalOverallIncludedComparisonTasksWithMultiplePRsAsPercentOfAllIncludedComparisonTasks}{86.02\%}
\newcommand{\EvalOverallMemberPRCountPerIncludedComparisonTaskMean}{4.62}
\newcommand{\EvalOverallNumberOfIncludedComparisonTasks}{186}
\newcommand{\EvalOverallRetainedCorrectnessTestIDCountsSummedAcrossIncludedComparisonTasks}{1721}
\newcommand{\EvalOverallRetainedPerformanceTestIDCountsSummedAcrossIncludedComparisonTasks}{623}
\newcommand{\EvalOverallRetainedScoringSuiteTestIDCountPerIncludedComparisonTaskMean}{12.60}
\newcommand{\EvalOverallRetainedScoringSuiteTestIDCountsSummedAcrossIncludedComparisonTasks}{2344}
\newcommand{\EvalSGLangDistinctChangedFilePathCountAcrossMemberPRsPerIncludedComparisonTaskMean}{19.99}
\newcommand{\EvalSGLangHistoricalPRAddedAndDeletedLineCountSummedPerIncludedComparisonTaskMean}{2,561.74}
\newcommand{\EvalSGLangMemberPRCountPerIncludedComparisonTaskMean}{4.31}
\newcommand{\EvalSGLangNumberOfIncludedComparisonTasks}{90}
\newcommand{\EvalSGLangRetainedScoringSuiteTestIDCountPerIncludedComparisonTaskMean}{12.86}
\newcommand{\EvalVLLMDistinctChangedFilePathCountAcrossMemberPRsPerIncludedComparisonTaskMean}{34.28}
\newcommand{\EvalVLLMHistoricalPRAddedAndDeletedLineCountSummedPerIncludedComparisonTaskMean}{3,751.12}
\newcommand{\EvalVLLMMemberPRCountPerIncludedComparisonTaskMean}{5.32}
\newcommand{\EvalVLLMNumberOfIncludedComparisonTasks}{78}
\newcommand{\EvalVLLMRetainedScoringSuiteTestIDCountPerIncludedComparisonTaskMean}{12.31}
\newcommand{\FailAnalysisOverallNumberOfDiagnosedSubmissions}{1,116}
\newcommand{\FailAnalysisOverallNumberOfConfirmedDefects}{1,136}
\newcommand{\FailAnalysisOverallNumberOfContinuationProbeConfirmedDefects}{133}
\newcommand{\FailAnalysisOverallNumberOfUndeterminedDefectLeads}{666}
\newcommand{\FailAnalysisOverallNumberOfConfirmedDeliberateOmissionDefects}{301}
\newcommand{\FailAnalysisOverallCopilotGptSixPointOneSolReasoningEffortMaxRunOneFailureOriginFalsePremiseAsPercentOfModelConfirmedDeliberateOmissionDefects}{60.87\%}
\newcommand{\FailAnalysisOverallSymptomMissingBehaviorOrCornerCaseFailureOriginPrematureActionAsPercentOfSymptomConfirmedDeliberateOmissionDefects}{4.23\%}
\newcommand{\FailAnalysisOverallSymptomCorrectButSlowFailureOriginPrematureActionAsPercentOfSymptomConfirmedDeliberateOmissionDefects}{35.71\%}
\newcommand{\FailAnalysisOverallCognitiveOriginAttemptedDidItWrongAsPercentOfConfirmedDefects}{49.30\%}
\newcommand{\FailAnalysisOverallCognitiveOriginConsideredChoseNotToDoItAsPercentOfConfirmedDefects}{26.50\%}
\newcommand{\FailAnalysisOverallCognitiveOriginNeverConsideredItAsPercentOfConfirmedDefects}{22.62\%}
\newcommand{\FailAnalysisOverallFailureOriginFalsePremiseAsPercentOfConfirmedDeliberateOmissionDefects}{39.20\%}
\newcommand{\StackCorpusVLLMAllStacks}{426}
\newcommand{\StackCorpusVLLMMemberPRCountPerStackMean}{20.53}
\newcommand{\StackCorpusVLLMComponentFeatureCountPerStackMean}{4.59}
\newcommand{\StackCorpusVLLMHistoricalPRAddedAndDeletedLineCountSummedPerStackMean}{12,374.02}
\newcommand{\StackCorpusSGLangAllStacks}{285}
\newcommand{\StackCorpusSGLangMemberPRCountPerStackMean}{10.81}
\newcommand{\StackCorpusSGLangComponentFeatureCountPerStackMean}{4.07}
\newcommand{\StackCorpusSGLangHistoricalPRAddedAndDeletedLineCountSummedPerStackMean}{6,410.62}
\newcommand{\StackCorpusOverallAddedDistinctPRSetsAbsentFromFeatureCatalog}{711}
\newcommand{\StackCorpusOverallAddedDistinctPRSetsAsPercentOfDistinctPRSetsInFeatureCatalog}{39.15\%}
\newcommand{\StackEvalVLLMCompositeNumberOfIncludedTasks}{16}
\newcommand{\StackEvalVLLMCompositeMemberPRCountPerIncludedTaskMean}{8.62}
\newcommand{\StackEvalVLLMCompositeHistoricalPRAddedAndDeletedLineCountSummedPerIncludedTaskMean}{4,069.06}
\newcommand{\StackEvalVLLMCompositeDistinctChangedFilePathCountAcrossMemberPRsPerIncludedTaskMean}{43.75}
\newcommand{\StackEvalVLLMCompositeRetainedScoringSuiteTestIDCountPerIncludedTaskMean}{24.62}
\newcommand{\StackEvalVLLMLinkedComponentNumberOfIncludedTasks}{47}
\newcommand{\StackEvalVLLMLinkedComponentMemberPRCountPerIncludedTaskMean}{2.83}
\newcommand{\StackEvalVLLMLinkedComponentHistoricalPRAddedAndDeletedLineCountSummedPerIncludedTaskMean}{1,364.04}
\newcommand{\StackEvalVLLMLinkedComponentDistinctChangedFilePathCountAcrossMemberPRsPerIncludedTaskMean}{17.98}
\newcommand{\StackEvalVLLMLinkedComponentRetainedScoringSuiteTestIDCountPerIncludedTaskMean}{6.19}
\newcommand{\StackEvalSGLangCompositeNumberOfIncludedTasks}{17}
\newcommand{\StackEvalSGLangCompositeMemberPRCountPerIncludedTaskMean}{6.76}
\newcommand{\StackEvalSGLangCompositeHistoricalPRAddedAndDeletedLineCountSummedPerIncludedTaskMean}{3,876.88}
\newcommand{\StackEvalSGLangCompositeDistinctChangedFilePathCountAcrossMemberPRsPerIncludedTaskMean}{30.76}
\newcommand{\StackEvalSGLangCompositeRetainedScoringSuiteTestIDCountPerIncludedTaskMean}{15.47}
\newcommand{\StackEvalSGLangLinkedComponentNumberOfIncludedTasks}{46}
\newcommand{\StackEvalSGLangLinkedComponentMemberPRCountPerIncludedTaskMean}{2.07}
\newcommand{\StackEvalSGLangLinkedComponentHistoricalPRAddedAndDeletedLineCountSummedPerIncludedTaskMean}{1,125.67}
\newcommand{\StackEvalSGLangLinkedComponentDistinctChangedFilePathCountAcrossMemberPRsPerIncludedTaskMean}{12.96}
\newcommand{\StackEvalSGLangLinkedComponentRetainedScoringSuiteTestIDCountPerIncludedTaskMean}{5.09}
\newcommand{\StackEvalOverallCompositeNumberOfIncludedTasks}{33}
\newcommand{\StackEvalOverallCompositeRetainedScoringSuiteTestIDCountsSummedAcrossIncludedTasks}{657}
\newcommand{\StackEvalOverallCompositeRetainedCorrectnessTestIDCountsSummedAcrossIncludedTasks}{426}
\newcommand{\StackEvalOverallCompositeRetainedPerformanceTestIDCountsSummedAcrossIncludedTasks}{231}
\newcommand{\StackEvalOverallCompositeMemberPRCountPerIncludedTaskMean}{7.67}
\newcommand{\StackEvalOverallCompositeHistoricalPRAddedAndDeletedLineCountSummedPerIncludedTaskMean}{3,970.06}
\newcommand{\StackEvalOverallCompositeDistinctChangedFilePathCountAcrossMemberPRsPerIncludedTaskMean}{37.06}
\newcommand{\StackEvalOverallCompositeRetainedScoringSuiteTestIDCountPerIncludedTaskMean}{19.91}
\newcommand{\StackEvalOverallLinkedComponentNumberOfIncludedTasks}{93}
\newcommand{\StackEvalOverallLinkedComponentMemberPRCountPerIncludedTaskMean}{2.45}
\newcommand{\StackEvalOverallLinkedComponentHistoricalPRAddedAndDeletedLineCountSummedPerIncludedTaskMean}{1,246.14}
\newcommand{\StackEvalOverallLinkedComponentDistinctChangedFilePathCountAcrossMemberPRsPerIncludedTaskMean}{15.49}
\newcommand{\StackEvalOverallLinkedComponentRetainedScoringSuiteTestIDCountPerIncludedTaskMean}{5.65}
\newcommand{\StackEvalOverallNumberOfDistinctIncludedDeclaredComponentTasks}{93}
\newcommand{\StackResultsOverallComponentMeanALTScoreAcrossFullyPairedStacksAsPercent}{41.65\%}
\newcommand{\StackResultsOverallCompositeMeanALTScoreAcrossFullyPairedStacksAsPercent}{13.53\%}
\newcommand{\StackResultsOverallFeatureCountBinTwoCompositeMeanALTScoreAsPercent}{18.23\%}
\newcommand{\StackResultsOverallFeatureCountBinFourOrMoreComponentMeanALTScoreAsPercent}{48.49\%}
\newcommand{\StackResultsOverallFeatureCountBinFourOrMoreCompositeMeanALTScoreAsPercent}{6.51\%}
\newcommand{\StackResultsOverallCorrectnessAllTransfersNumberOfEligiblePairs}{624}
\newcommand{\StackResultsOverallCorrectnessAllTransfersPassToFailAsPercentOfEligiblePairs}{23.72\%}
\newcommand{\StackResultsOverallCorrectnessAllTransfersFailToPassAsPercentOfEligiblePairs}{7.85\%}
\newcommand{\StackResultsOverallPerformanceAllTransfersNumberOfEligiblePairs}{261}
\newcommand{\StackResultsOverallPerformanceAllTransfersLowerScoreAsPercentOfEligiblePairs}{67.05\%}
\newcommand{\StackResultsOverallPerformanceAllTransfersHigherScoreAsPercentOfEligiblePairs}{24.14\%}
\newcommand{\StackResultsSingleModelCorrectnessAllTransfersNumberOfEligiblePairs}{208}
\newcommand{\StackResultsSingleModelPerformanceAllTransfersNumberOfEligiblePairs}{87}
\newcommand{\StackResultsOverallCopilotGptSixPointOneSolReasoningEffortMaxRunOneComponentMeanALTScoreAcrossFullyPairedStacksAsPercent}{43.22\%}
\newcommand{\StackResultsOverallCopilotGptSixPointOneSolReasoningEffortMaxRunOneCompositeMeanALTScoreAcrossFullyPairedStacksAsPercent}{16.34\%}
\newcommand{\StackResultsOverallStackFailureNumberOfDiagnosedRuns}{99}
\newcommand{\StackResultsOverallStackFailureExecutionSlipSubmissionsAsPercentOfDiagnosedRuns}{27.27\%}
\newcommand{\StackResultsOverallStackFailureFailsToExecuteSubmissionsAsPercentOfDiagnosedRuns}{15.15\%}
\newcommand{\StackResultsOverallComponentFailureNumberOfDiagnosedRuns}{279}
\newcommand{\StackResultsOverallComponentFailureExecutionSlipSubmissionsAsPercentOfDiagnosedRuns}{15.41\%}
\newcommand{\StackResultsOverallComponentFailureFailsToExecuteSubmissionsAsPercentOfDiagnosedRuns}{5.02\%}
\newcommand{\ValidationAuditFIRESampledMultiPRFeatures}{30}
\newcommand{\ValidationAuditFIRECoherentCapabilityFeatures}{30}
\newcommand{\ValidationAuditFIRECompleteUpstreamPRSetFeatures}{25}
\newcommand{\ValidationAuditFIREIncompleteUpstreamPRSetFeatures}{5}
\newcommand{\ValidationAuditFeatureExcludedTestIDsAsPercentOfAssembledTests}{15.07\%}
\newcommand{\ValidationAuditStackExcludedTestIDsAsPercentOfAssembledTests}{33.10\%}
\newcommand{\ValidationAuditFeatureSubmissionsCaughtByDivergenceCorrectnessTests}{184}
\newcommand{\ValidationAuditFASTSampledTasks}{20}
\newcommand{\ValidationAuditFASTSampledRetainedTests}{250}
\newcommand{\ValidationAuditFASTDesignFreedomPreservedSpecs}{19}
\newcommand{\ValidationAuditFASTCoreMechanismCoveredSuites}{19}
\newcommand{\ValidationAuditFASTPinnedSurfaceAdherentTests}{241}
\newcommand{\ValidationAuditFASTOverconstrainedTests}{9}
\newcommand{\ValidationAuditFASTEndToEndFeatureCandidates}{224}
\newcommand{\ValidationAuditFASTEndToEndSnapshotBoundaryHaltedRuns}{3}
\newcommand{\ValidationAuditFASTEndToEndValidatedFeatureYieldAsPercent}{83.04\%}
\newcommand{\ValidationAuditFeatureEvaluatedSubmissions}{1,116}
\newcommand{\ValidationAuditFeatureGateRejectedSubmissions}{91}
\newcommand{\ValidationAuditFeatureGateRejectedAsPercentOfSubmissions}{8.15\%}
\newcommand{\ValidationAuditGateSampledPasses}{10}
\newcommand{\ValidationAuditGateSampledRejections}{10}
\newcommand{\ValidationAuditGateConfirmedOutcomes}{20}
\newcommand{\ValidationAuditGateAlternateDefectRejections}{1}
\newcommand{\ValidationAuditStackLaunchedCandidates}{36}
\newcommand{\ValidationAuditStackGradedTasks}{35}
\newcommand{\ValidationAuditStackGradedYieldAsPercent}{97.22\%}

%% file: sections/abstract.tex
\begin{abstract}
Benchmarking coding agents beyond localized patches requires a scalable supply of executable feature-implementation tasks.
While prior work extracts features from a single repository snapshot, we observe that repository histories capture real-world feature development, providing a rich source of task candidates.
We therefore build two agentic pipelines to automate task synthesis from these histories.
FIRE reconstructs coherent features from changes scattered across pull requests and composes related features into stacks for joint implementation.
FAST translates historical implementations into executable tasks that assess functional correctness and performance without prescribing internal design choices.
We apply FIRE to three ML systems, vLLM, SGLang, and DeepSpeed, identifying \CorpusOverallAllFinalFeatures{} features and \StackCorpusOverallAddedDistinctPRSetsAbsentFromFeatureCatalog{} additional stack candidates.
Using FAST, we construct EvoStackBench, a benchmark comprising \EvalOverallNumberOfIncludedComparisonTasks{} feature tasks and \StackEvalOverallCompositeNumberOfIncludedTasks{} stack tasks.
Among six evaluated configurations, Copilot with GPT-6.1 Sol achieves the highest mean feature-task score of only \EvalOverallCopilotGptSixPointOneSolReasoningEffortMaxRunOneALTScorePerIncludedComparisonTaskMeanAsPercent{}.
Feature stacks further increase task difficulty across three evaluated configurations, with GPT-6.1 Sol scoring \StackResultsOverallCopilotGptSixPointOneSolReasoningEffortMaxRunOneComponentMeanALTScoreAcrossFullyPairedStacksAsPercent{} on their constituent features but only \StackResultsOverallCopilotGptSixPointOneSolReasoningEffortMaxRunOneCompositeMeanALTScoreAcrossFullyPairedStacksAsPercent{} when implementing them jointly.
\end{abstract}

%% file: sections/intro.tex
\section{Introduction}
\label{sec:intro}

Coding agents have become increasingly effective at resolving software engineering tasks scoped to individual issues or pull requests (PRs), with leading results approaching saturation on SWE-bench-style benchmarks~\citep{vals2026swebenchverified,dan2026swebenchprov2}.
Recent work examines whether these gains extend to more substantial development tasks, probing where agents still fall short in implementing complete features~\citep{zhou2026featurebench,li2025feabench,du2026swedev} and making broader software design decisions~\citep{yang2026programbench}.
Here, a feature denotes a coherent addition to or extension of a system capability, organized around a common functional or performance objective.
Evaluating agents' ability to implement such features calls for a sustained supply of coherent, executable tasks grounded in real development goals.

Existing automated approaches carve features out of a single repository snapshot by tracing test dependencies~\citep{zhou2026featurebench} or isolating implemented functionality~\citep{ye2026codemidas}.
In a single final state, however, earlier capabilities are often depended upon by later code and iterative upgrades are folded together, limiting which features can be cleanly extracted.
To expand task supply, we draw on a key insight: repository development histories record how capabilities were introduced and extended, enabling us to recover features at the historical points where changes jointly implement them.
Because each recovered feature encapsulates a self-contained capability, related features can also be reused and composed into broader stacks.

However, turning raw history into such feature or stack candidates and then into executable tasks is challenging.
In a common development workflow, merged PRs are recorded chronologically and grouped into releases.
Yet individual PRs target incremental review rather than feature boundaries, so one capability often spans nonconsecutive changes interleaved with unrelated edits.
Conversely, larger development units, such as the release transitions and extended intervals used in prior benchmarks~\citep{le2025sweevo,chen2026sweci}, are usually time-bound.
Existing historical units are therefore either too fragmented at the PR level to capture complete capabilities or too coarse-grained across intervals to isolate individual features and reveal the functional relationships needed for meaningful composition.
Even once coherent candidates are identified, working across development history rules out directly reusing existing repository environments or PR artifacts.
Dependencies drift over time, while accompanying PR descriptions and tests target partial edits or historical internals rather than the complete task.
Conventionally, such feature recovery and composition, alongside task construction, rely on significant human expert effort, posing scalability challenges on longer histories and larger repositories.
Fortunately, with growing capabilities in agents, we see the potential to leverage agents to handle the procedures automatically at scale.

\textbf{Our approach.}
We realize this opportunity through two dedicated agentic pipelines.
To expand the supply of coherent task candidates, FIRE (Feature Inference from Repository Evolution) recovers reusable features from PR history and composes them into more demanding stacks.
To turn selected candidates into executable benchmark tasks, FAST (Feature-based Agentic Synthesis of Tasks) constructs behavioral specifications, prepares execution environments, and generates correctness and performance test suites.

We instantiate our approach in large-scale machine learning infrastructure, using vLLM~\citep{kwon2023vllm} and SGLang~\citep{zheng2024sglang} for inference serving and DeepSpeed~\citep{rasley2020deepspeed} for distributed training.
These systems provide the software foundation for modern AI, but developing features for them often requires coordinating their effects across multiple runtime components, such as scheduling, memory management, and execution.
Implementations must also use hardware efficiently and meet demanding performance requirements.
The repositories' PR histories contain the changes that implement these features, providing rich source material for feature recovery and task construction.
Across these repositories, FIRE recovers \CorpusOverallAllFinalFeatures{} features.
Further stacking features from vLLM and SGLang adds \StackCorpusOverallAddedDistinctPRSetsAbsentFromFeatureCatalog{} task candidates with distinct PR sets absent from the original feature catalogs.
Sampling candidates from these catalogs under compute and hardware constraints, we use FAST to construct EvoStackBench, an executable benchmark of \EvalOverallNumberOfIncludedComparisonTasks{} feature tasks across the three repositories and \StackEvalOverallCompositeNumberOfIncludedTasks{} stack tasks from vLLM and SGLang.
We evaluate coding agents on these tasks for functional correctness and performance relative to historical reference implementations.

\textbf{Key findings.}
Copilot with GPT-6.1 Sol achieves the highest mean feature-task score at \EvalOverallCopilotGptSixPointOneSolReasoningEffortMaxRunOneALTScorePerIncludedComparisonTaskMeanAsPercent{}, leaving substantial room for improvement.
Even this configuration achieves full correctness on only \EvalOverallCopilotGptSixPointOneSolReasoningEffortMaxRunOneIncludedComparisonTasksPassingAllRetainedCorrectnessTestsAsPercentOfIncludedComparisonTasksWithRetainedCorrectnessTests{} of tasks, and its fully correct implementations still fall short of reference performance on average.
Task scores do not simply decline with PR count or code churn, while agent-assisted diagnosis finds that overlooked (\FailAnalysisOverallCognitiveOriginNeverConsideredItAsPercentOfConfirmedDefects{}) and deliberately omitted (\FailAnalysisOverallCognitiveOriginConsideredChoseNotToDoItAsPercentOfConfirmedDefects{}) requirements together account for nearly as many confirmed defects as execution slips, exposing gaps in planning and requirement monitoring.
Beyond individual features, stacking substantially increases difficulty across all three evaluated Copilot Sol configurations, with even top-scoring GPT-6.1 Sol dropping from \StackResultsOverallCopilotGptSixPointOneSolReasoningEffortMaxRunOneComponentMeanALTScoreAcrossFullyPairedStacksAsPercent{} across constituent features to \StackResultsOverallCopilotGptSixPointOneSolReasoningEffortMaxRunOneCompositeMeanALTScoreAcrossFullyPairedStacksAsPercent{} when implementing them jointly.
Stack case studies also illustrate how agents introduce unintended cross-feature interactions and rely on code assumptions or narrow self-checks that reinforce mistaken interpretations, underscoring the need for thorough executable testing over surface inspection.

In summary, this paper makes the following contributions:
\begin{itemize}
  \setlength{\itemsep}{0pt}
  \setlength{\parsep}{0pt}
  \setlength{\parskip}{0pt}
  \item
An agentic construction system that recovers coherent features along development histories, expands the candidate pool through related feature combinations, and converts selected candidates into executable tasks with behavioral specifications and evaluation suites.
  \item
EvoStackBench, a benchmark of history-grounded feature and feature-stack implementation tasks in ML systems, assessing correctness and performance while leaving internal design choices open.
  \item
An empirical characterization of current agents' limitations in delivering complete systems capabilities through feature-task evaluation, analysis of requirement-handling failures, and comparisons of independent component and stack implementations.
\end{itemize}

%% file: sections/background.tex
\section{Related Work}
\label{sec:bg}

Existing coding benchmarks lack a scalable way to isolate coherent features from repository histories.
Beyond issue-level~\citep{jimenez2024swebench,deng2025swebenchpro} and whole-program~\citep{yang2026programbench} tasks, feature benchmarks~\citep{du2026swedev,li2025feabench,chen2026featbench,jiang2026doc2feat} either extract only functionality separable in one snapshot~\citep{zhou2026featurebench,ye2026codemidas} or rely on self-contained PRs that may miss multi-PR capabilities.
Conversely, evolution benchmarks bundle changes across release boundaries, development intervals, or sequential milestones or stages~\citep{le2025sweevo,chen2026sweci,deng2026swemilestone,wang2026featurearc}, while commit-untangling tools split completed edits into atomic commits~\citep{hou2026colauntangle,jiang2026ructangle}.
FIRE instead recovers coherent features across PR histories and further composes related features into controllable stacks.

Automated synthesis pipelines scale task creation, yet prior execution-based frameworks construct standalone tasks without composing feature stacks or synthesizing performance suites.
Unlike static judges that leave runtime behavior and performance unverified~\citep{tong2024codejudge,jiang2026codejudgebench,you2026agentasajudgesurvey}, execution-based pipelines construct runnable environments and test oracles from code and development records~\citep{wang2025swebenchplusplus,yang2025swesmith,jain2025r2egym,chen2026sweuniverse,ye2026codemidas,li2026weave,lam2026releasesynth}.
FAST extends this paradigm to multi-PR features and stacks with design-open specifications, performance suites, and component-test adaptation.

Existing systems benchmarks trade off cross-subsystem scope against automated task construction.
Prior suites either focus on isolated GPU kernels and performance optimization~\citep{ouyang2025kernelbench,xing2026flashinferbench,shetty2025gso,he2026sweperf,nangia2026isobench,yeon2026inferencebench} or rely on expert curation for broader infrastructure engineering~\citep{xue2026filesystemphibench,williams2026sweserve,ding2026phibench,deng2026infradev}.
Our pipelines automate historical feature discovery and correctness-and-performance task synthesis across interacting ML subsystems.

%% file: sections/construction.tex
\section{Construction System}
\label{sec:construction}

Our construction system turns repository PR histories into executable feature implementation tasks through two agentic pipelines.
FIRE recovers features from repository history and expands the task-candidate pool by composing related features into stacks (Section~\ref{sec:construction-history}).
FAST converts selected features or stacks into behavioral task specifications, execution environments, and correctness and performance test suites (Section~\ref{sec:construction-tasks}).

\subsection{FIRE: Agentic Feature Discovery and Stacking}
\label{sec:construction-history}

Traversing a repository's PR timeline uncovers capabilities developed across its history rather than from a single snapshot.
Modern LLM agents make this traversal feasible by interpreting PR descriptions and code changes in repository context.
However, applying this reasoning directly to long histories (e.g., over 20K PRs, \citealp{vllm2026prhistory,sglang2026prhistory}) can exceed their context capacity and incur excessive search costs.
To address these challenges, FIRE turns repository commit histories into PR-level semantic dependency graphs and uses agent-guided analysis to structure feature recovery and composition through three complementary techniques:
(1) \textbf{\emph{Progressive dependency filtering}} combines inexpensive temporal and syntactic filters with agent-based semantic review to limit the cost of identifying PR dependencies.
(2) \textbf{\emph{Feature boundary recovery}} recovers coherent PR groups from the pruned graphs and consolidates repeated or complementary discoveries into a feature catalog.
(3) \textbf{\emph{Scalable feature stacking}} guides the proposal, refinement, and assessment of related feature combinations from this catalog to produce broader task candidates.

\begin{figure*}[t]
  \centering
  \includegraphics[width=\textwidth]{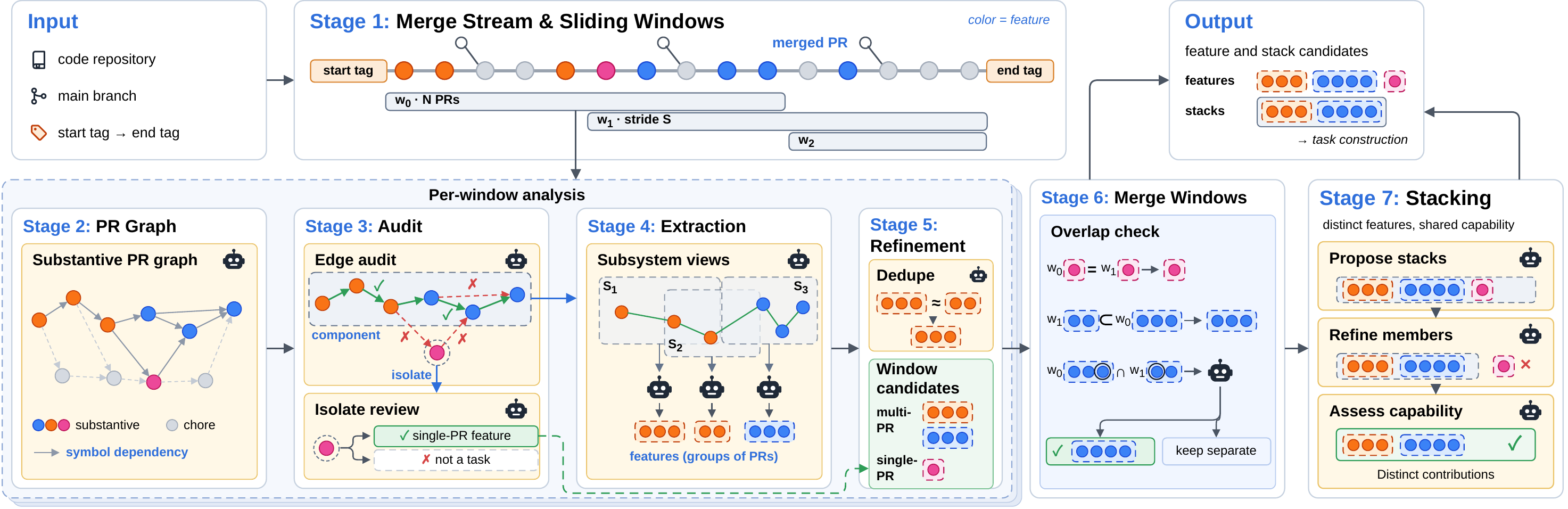}
  \caption{
Overview of the FIRE pipeline for recovering features and composing stacks from PR history.
  }
  \label{fig:sliding-window-pipeline}
\end{figure*}

\mypara{Progressive dependency filtering.}
Building the dependency graph by exhaustively assessing every pair in a history of $P$ PRs requires $O(P^2)$ semantic judgments.
In practice, however, PRs implementing the same feature often build on one another and cluster in time despite unrelated intervening changes.
Moreover, their semantic dependencies rarely occur without code-level syntactic links.
FIRE therefore restricts the graph construction to bounded PR windows, with overlap to avoid separating semantically dependent PR pairs at window boundaries (Figure~\ref{fig:sliding-window-pipeline}, Stage~1).
Within each window, FIRE uses inexpensive static analysis (AST symbol def-use, \texttt{pyright} type resolution, and patch applicability) to construct candidate dependency graphs from syntactic links between PRs (Figure~\ref{fig:sliding-window-pipeline}, Stage~2).
Agents further remove chore PRs with little relevance to feature implementation (e.g., documentation-only updates or formatting changes) and prune syntactic links among the remaining substantive PRs that do not represent semantic dependencies (Figure~\ref{fig:sliding-window-pipeline}, Stages~2 and~3).

\mypara{Feature boundary recovery.}
Even after dependency filtering, shared infrastructure PRs can still link individually coherent features into large connected components.
However, within a codebase's loosely coupled subsystems (e.g., LoRA or KV caching in a serving engine), a feature is typically localized to one subsystem even when individual PRs within it also touch others.
FIRE therefore assigns each substantive PR to all relevant subsystem groups and uses agents to recover features within each group from PR descriptions and code changes (Figure~\ref{fig:sliding-window-pipeline}, Stage~4).
Within each window, FIRE consolidates repeated or complementary discoveries from overlapping subsystem groups and retains isolated PRs suitable as standalone tasks (Figure~\ref{fig:sliding-window-pipeline}, Stages~3 and~5).
Across windows, FIRE merges discoveries of the same feature while preserving distinct features that share PRs, producing a consolidated feature catalog (Figure~\ref{fig:sliding-window-pipeline}, Stage~6).

\mypara{Scalable feature stacking.}
Treating each recovered feature as a standalone task ties candidate supply to catalog size and overlooks the opportunity to combine features into more demanding implementation tasks.
To form coherent combinations while constraining the combinatorial search, FIRE groups features by the subsystem labels inherited from their constituent PRs.
Within each group, an agent proposes stacks using compact feature summaries, such as titles and constituent PR descriptions, enabling it to consider more features within its context budget (Figure~\ref{fig:sliding-window-pipeline}, Stage~7).
A refinement agent then revises each proposed stack using detailed implementation evidence (PR diffs and repository context), and a separate agent audits stack coherence, with accepted stacks joining standalone features as candidates for FAST (Section~\ref{sec:construction-tasks}).

\subsection{FAST: From Capabilities to Executable Tasks}
\label{sec:construction-tasks}

FAST turns the feature and stack candidates produced by FIRE into executable benchmark tasks.

\begin{figure*}[htbp!]
  \centering
  \includegraphics[width=\textwidth]{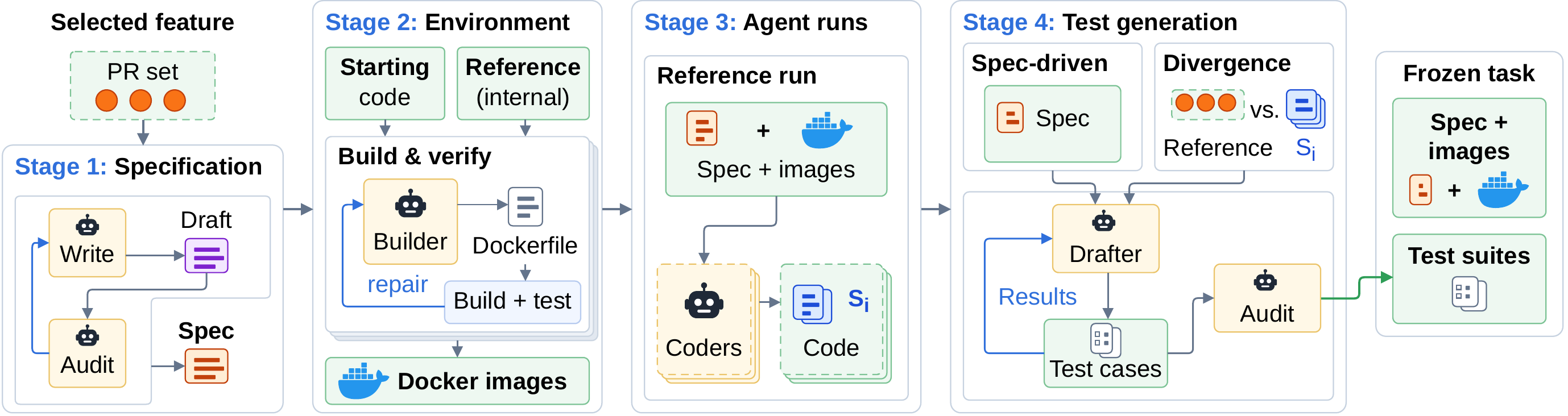}
  \caption{
Overview of the FAST pipeline for constructing executable tasks, environments, and evaluation suites.
}
  \label{fig:evaluation-pipeline}
\end{figure*}

Although descriptions and tests accompany the constituent PRs, they capture individual changes at separate points in development rather than the complete task.
They may also encode assumptions specific to the historical implementation, leaving gaps in requirements and test coverage or constraining other valid internal designs.
Reconstructing runnable environments at historical snapshots is similarly nontrivial, as dependencies drift over time and existing build environments (e.g., CI/CD workflows) sometimes lack the external artifacts required by a task.
FAST therefore addresses these limitations through agentic loops for behavioral specification generation, environment preparation, and test generation and validation (Figure~\ref{fig:evaluation-pipeline}).

\mypara{Specification generation.}
Implementing a complete feature or stack requires agents to make design decisions within the existing codebase.
FAST therefore uses a drafting agent to infer behavioral requirements from the constituent PRs' implementations and produce a specification that fixes functional and performance requirements and necessary public interfaces while leaving internal design choices open~\citep{ye2026codemidas}.
An auditing agent checks each draft for unnecessary implementation constraints and gaps that could let trivial stubs satisfy the written requirements, feeding its findings back to the drafting agent in an iterative revision loop (Figure~\ref{fig:evaluation-pipeline}, Stage~1).

\mypara{Environment preparation.}
Historical source snapshots alone do not provide all development and execution prerequisites, such as compatible dependencies and external artifacts required by the task.
FAST therefore uses a build agent to generate and iteratively refine Dockerfiles that provision these prerequisites locally, using build checks and smoke tests of existing functionality guided by the task specification.
The resulting Dockerfiles construct two environments from historical snapshots: one excluding the selected PRs as the evaluated agents' starting point, and one including them for internal test generation and validation (Figure~\ref{fig:evaluation-pipeline}, Stage~2).

\mypara{Test generation and validation.}
\label{sec:construction-quality}
Directly reusing tests from constituent PRs is overly restrictive and possibly outdated, as those tests often require internal interfaces specific to the historical implementation or rely on intermediate behavior that later PRs may alter.
FAST therefore uses agents to construct correctness and performance tests around the task specification, with complementary generation and validation procedures for test-suite completeness and soundness (Figure~\ref{fig:evaluation-pipeline}, Stage~4).
To broaden coverage beyond specification-driven tests, FAST also runs separate coding agents on each task to obtain candidate implementations (Figure~\ref{fig:evaluation-pipeline}, Stage~3).
Dedicated test-generation agents then compare these candidates with the historical implementation, used as the reference, and construct end-to-end divergence tests targeting suspected violations of the task requirements (Figure~\ref{fig:evaluation-pipeline}, Stage~4).

To ensure test soundness, drafting agents iteratively refine tests by checking whether execution evidence supports each test's intended claim.
This evidence includes reference runs for all tests and additional runs on the motivating candidates for divergence tests.
A separate auditing agent then acts as a validation gate by assessing the test code against the task specification and execution evidence, checking whether observed outcomes reflect the targeted behavior rather than invalid test assumptions or unrelated execution effects.
Only tests that pass on the historical reference and satisfy the audit's validity and feasibility checks are retained.
Because retained tests exercise only public interfaces, submissions can still pass black-box checks by delegating core mechanisms to pre-existing fallbacks on certain tasks.
FAST therefore pairs each suite with a two-stage qualification gate, combining specification-blind mechanism discovery with a specification-grounded judge to reject confirmed shortcuts while preserving alternative designs.

For feature stacks, FAST reuses component tests to preserve established coverage of constituent capabilities and avoid rediscovering the same checks and failure cases.
Because composition can change test assumptions, an adaptation agent assesses component tests against the stack specification and retains, revises, or excludes them accordingly.
FAST combines applicable component tests with specification-driven and divergence tests generated for the complete stack, subjecting all tests to the same validation process.

%% file: sections/benchmark.tex
\section{Benchmark Collection and Characteristics}
\label{sec:benchmark}

\subsection{Feature Discovery and Stacking}
\label{sec:benchmark-selection}

We analyze the histories of vLLM from v0.3.0 to v0.21.0, SGLang from v0.2.0 to v0.5.10, and DeepSpeed from v0.6.3 to v0.19.3.
As shown in Table~\ref{tab:benchmark-collection}, multi-PR features account for \CorpusOverallFinalFeaturesWithMultiplePRsAsPercentOfAllFinalFeatures{} of all discovered features, indicating that treating each PR as a standalone feature can capture only part of a feature's implementation.

\begin{table}[!ht]
  \centering
  \small
  \setlength{\tabcolsep}{2pt}
  \input{plots/tables/benchmark_collection.tex}
  \caption{
FIRE feature-discovery and stacking statistics.
PR counts deduplicate overlapping windows, Subst.\ PRs denotes classifier-retained PRs, and stack ratios report means.
  }
  \label{tab:benchmark-collection}
\end{table}

The two stack catalogs add \StackCorpusOverallAddedDistinctPRSetsAbsentFromFeatureCatalog{} distinct PR-set candidates absent from the original feature catalogs, increasing their combined number of distinct candidate PR sets by \StackCorpusOverallAddedDistinctPRSetsAsPercentOfDistinctPRSetsInFeatureCatalog{} (Table~\ref{tab:benchmark-collection}).
Stacking also expands candidate scope, with distributions shifted toward higher PR counts and historical churn than those of individual features in both repositories (Figure~\ref{fig:corpus-characteristics}, detailed in Appendix~\ref{sec:benchmark-statistics}).

\begin{figure}[ht]
  \centering
  \includegraphics[width=\columnwidth]{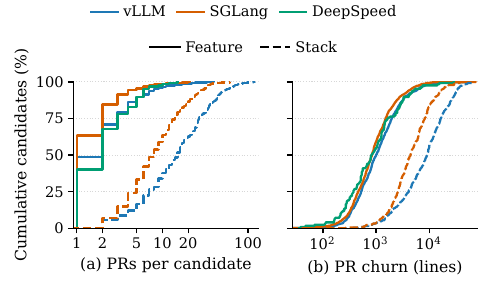}
  \caption{
Cumulative distributions of PR counts and all-file-type historical line churn across the FIRE feature and stack catalogs.
  }
  \label{fig:corpus-characteristics}
\end{figure}

\subsection{Executable Task Characteristics}
\label{sec:benchmark-composition}
\label{sec:benchmark-tasks}

Sampling substantive system-level capabilities from the FIRE catalogs under our compute budget and hardware compatibility constraints, we run FAST end-to-end on \ValidationAuditFASTEndToEndFeatureCandidates{} feature candidates (Section~\ref{sec:construction-tasks}).
Each task takes its starting codebase from a commit 30 days before the earliest constituent PR to predate related changes, and its reference codebase comes from a commit containing all selected PRs to avoid merge conflicts.
FAST produces \EvalOverallNumberOfIncludedComparisonTasks{} validated feature tasks (\ValidationAuditFASTEndToEndValidatedFeatureYieldAsPercent{}) for the main comparison: \EvalVLLMNumberOfIncludedComparisonTasks{} from vLLM, \EvalSGLangNumberOfIncludedComparisonTasks{} from SGLang, and \EvalDeepSpeedNumberOfIncludedComparisonTasks{} from DeepSpeed.
The remaining runs halt mainly due to historical environment or hardware incompatibilities and model resource constraints, and only \ValidationAuditFASTEndToEndSnapshotBoundaryHaltedRuns{} runs halt due to incompatible starting or reference commits.
Among the validated feature tasks, \EvalOverallIncludedComparisonTasksWithMultiplePRsAsPercentOfAllIncludedComparisonTasks{} span multiple PRs.
The historical changes average \EvalOverallMemberPRCountPerIncludedComparisonTaskMean{} PRs, \EvalOverallHistoricalPRAddedAndDeletedLineCountSummedPerIncludedComparisonTaskMean{} lines added or deleted, and \EvalOverallDistinctChangedFilePathCountAcrossMemberPRsPerIncludedComparisonTaskMean{} modified files per task (Table~\ref{tab:task-characteristics} in Appendix~\ref{sec:benchmark-statistics}).

Across vLLM and SGLang, we run FAST on \ValidationAuditStackLaunchedCandidates{} composite stack candidates, producing \ValidationAuditStackGradedTasks{} graded stacks (\ValidationAuditStackGradedYieldAsPercent{}) and retaining \StackEvalOverallCompositeNumberOfIncludedTasks{} stacks with complete audited suites across all \StackEvalOverallNumberOfDistinctIncludedDeclaredComponentTasks{} distinct component tasks.

\subsection{Pipeline and Suite Validation}
\label{sec:benchmark-validation}

Experienced ML-system engineers manually audit recovered feature boundaries on \ValidationAuditFIRESampledMultiPRFeatures{} sampled multi-PR features across vLLM, SGLang, and DeepSpeed by inspecting member PRs and excluded neighboring changes.
All \ValidationAuditFIRECoherentCapabilityFeatures{} candidates define coherent capability goals, with \ValidationAuditFIRECompleteUpstreamPRSetFeatures{} of \ValidationAuditFIRESampledMultiPRFeatures{} capturing complete upstream PR sets and \ValidationAuditFIREIncompleteUpstreamPRSetFeatures{} omitting upstream helper or fix PRs whose runtime effects are screened during FAST reference validation.

Across the benchmark cohorts, FAST's soundness and feasibility audit excludes \ValidationAuditFeatureExcludedTestIDsAsPercentOfAssembledTests{} of assembled feature tests and \ValidationAuditStackExcludedTestIDsAsPercentOfAssembledTests{} of stack tests before freezing each suite, while divergence tests catch \ValidationAuditFeatureSubmissionsCaughtByDivergenceCorrectnessTests{} feature submissions that pass specification-driven correctness checks alone.
In a manual audit of \ValidationAuditFASTSampledTasks{} tasks and \ValidationAuditFASTSampledRetainedTests{} retained tests, \ValidationAuditFASTDesignFreedomPreservedSpecs{} of \ValidationAuditFASTSampledTasks{} specifications preserve internal design freedom, \ValidationAuditFASTCoreMechanismCoveredSuites{} of \ValidationAuditFASTSampledTasks{} suites cover the core capability mechanisms, and \ValidationAuditFASTPinnedSurfaceAdherentTests{} of \ValidationAuditFASTSampledRetainedTests{} tests adhere strictly to the pinned public surface.
Removing the \ValidationAuditFASTOverconstrainedTests{} over-constrained tests does not change any correctness-gate outcomes or score rankings in the matched comparisons.

Across the \ValidationAuditFeatureEvaluatedSubmissions{} feature submissions evaluated in Section~\ref{sec:eval}, FAST's qualification gate rejects \ValidationAuditFeatureGateRejectedSubmissions{} submissions (\ValidationAuditFeatureGateRejectedAsPercentOfSubmissions{}).
A manual audit of \ValidationAuditGateSampledPasses{} passed and \ValidationAuditGateSampledRejections{} rejected cases confirms all \ValidationAuditGateConfirmedOutcomes{} pass-or-reject outcomes, with \ValidationAuditGateAlternateDefectRejections{} rejection warranted by a separate runtime defect rather than the gate's stated rationale.

%% file: plots/tables/benchmark_collection.tex
\begin{tabular*}{\columnwidth}{@{\extracolsep{\fill}}lrrr@{}}
  \toprule
  \multicolumn{4}{@{}l}{\textbf{Feature discovery}} \\
  \midrule
  Repo. & PRs & Subst. PRs & Features \\
  \midrule
  vLLM & \CorpusVLLMDistinctPRsInDiscoveryStream & \CorpusVLLMAllSubstantivePRsInDiscoveryStream & \CorpusVLLMAllFinalFeatures \\
  SGLang & \CorpusSGLangDistinctPRsInDiscoveryStream & \CorpusSGLangAllSubstantivePRsInDiscoveryStream & \CorpusSGLangAllFinalFeatures \\
  DeepSpeed & \CorpusDeepSpeedDistinctPRsInDiscoveryStream & \CorpusDeepSpeedAllSubstantivePRsInDiscoveryStream & \CorpusDeepSpeedAllFinalFeatures \\
  \midrule
  \multicolumn{4}{@{}l}{\textbf{Feature stacking}} \\
  \midrule
  Repo. & Stacks & Features/stack & PRs/stack \\
  \midrule
  vLLM & \StackCorpusVLLMAllStacks & \StackCorpusVLLMComponentFeatureCountPerStackMean & \StackCorpusVLLMMemberPRCountPerStackMean \\
  SGLang & \StackCorpusSGLangAllStacks & \StackCorpusSGLangComponentFeatureCountPerStackMean & \StackCorpusSGLangMemberPRCountPerStackMean \\
  \bottomrule
\end{tabular*}

%% file: sections/eval.tex
\section{Evaluation}
\label{sec:eval}

\subsection{Experimental Setup}
\label{sec:eval-setup}

\mypara{Models and agent configurations.}
We evaluate six configurations on the same feature tasks: Copilot with GPT-5.6 Sol, GPT-6 Sol, GPT-6.1 Sol, or Grok-4.6, and Codex with GPT-5.5 or GPT-5.6 Sol.
Reasoning effort is \texttt{max} for all Sol configurations and \texttt{xhigh} for GPT-5.5 and Grok-4.6.

\mypara{Execution settings.}
Each agent receives a fresh task container with the starting codebase and task specification, but without the reference implementation or evaluation suite.
Network restrictions block online code retrieval while allowing the tested coding agent's LLM API requests through a local proxy.
Artifacts and dependencies required by the task specification, including model weights, remotely hosted configuration files, and pre-existing kernel libraries such as FlashAttention~\citep{dao2022flashattention}, are provisioned during FAST's environment-construction stage and made available locally to the agent.
We use NVIDIA B200 GPUs for SGLang and vLLM and NVIDIA RTX A6000 GPUs for DeepSpeed.
Each agent runs without an overall rollout timeout.
We report one rollout per task-configuration pair (setup details in Appendix~\ref{sec:eval-setup-appendix}).

\mypara{Task scoring.}
We evaluate each submission in a separate fresh container on the task's frozen suite of retained correctness and performance tests, recompiling modified native extensions when needed.
Each submission receives a task score equal to zero if it fails FAST's pre-test qualification gate (Section~\ref{sec:construction-quality}), baseline execution checks, or any correctness test.
When these checks pass, the score is the mean of the performance-test scores clipped to $[0,1]$, computed from submission and reference measurements ($m_{\text{sub}}, m_{\text{ref}}$) as $m_{\text{sub}}/m_{\text{ref}}$ for higher-is-better metrics (e.g., throughput) and $m_{\text{ref}}/m_{\text{sub}}$ for lower-is-better metrics (e.g., latency), with failed performance tests contributing zero.
Tasks without performance tests receive a score of one when these checks pass.
Although the reference codebase can include unrelated commits merged after the starting codebase, correctness tests check behavioral requirements directly, and every evaluated configuration shares the same starting codebase and reference measurements $m_{\text{ref}}$ on each task.
Because intervening commits can either optimize shared execution paths or add abstraction and dispatch overhead, $m_{\text{ref}}$ serves as a practical reference target rather than an isolated upper bound, and clipping at one bounds credit when a submission runs faster.

\subsection{Feature-Task Evaluation}
\label{sec:eval-feature}

\subsubsection{Overall Performance}
\label{sec:eval-overall}

\begin{table*}[!ht]
  \centering
  \small
  \setlength{\tabcolsep}{3pt}
  \input{plots/tables/generated/model_results_tabular.tex}  \caption{%
    Mean feature-task scores and per-task resource use across \EvalOverallNumberOfIncludedComparisonTasks{} tasks.
    \%Corr Resolved denotes full correctness, and \%Perf averages performance over each configuration's fully correct tasks (\EvalOverallCodexGptFivePointFiveReasoningEffortXhighRunOneNumberOfIncludedComparisonTasksInMeanPerformanceScoreConditionalOnFullCorrectnessDenominator{} to \EvalOverallCopilotGptSixPointOneSolReasoningEffortMaxRunOneNumberOfIncludedComparisonTasksInMeanPerformanceScoreConditionalOnFullCorrectnessDenominator{} tasks).%
  }
  \label{tab:model-results}
\end{table*}
Copilot with GPT-6.1 Sol achieves the highest mean score at \EvalOverallCopilotGptSixPointOneSolReasoningEffortMaxRunOneALTScorePerIncludedComparisonTaskMeanAsPercent{} (Table~\ref{tab:model-results}), followed by Copilot with GPT-6 Sol at \EvalOverallCopilotGptSixSolReasoningEffortMaxRunOneALTScorePerIncludedComparisonTaskMeanAsPercent{}, and all evaluated configurations remain substantially below full credit.
Agents struggle to satisfy all functional requirements, and even fully correct implementations do not consistently match reference performance.

Recorded costs vary substantially across configurations without following the task-score ranking.
The highest-scoring configuration, Copilot with GPT-6.1 Sol, also has the lowest recorded mean cost at \$\EvalOverallCopilotGptSixPointOneSolReasoningEffortMaxRunOneCostInUSDPerIncludedComparisonTaskMeanWithoutCurrencySymbolForTable{} per task, compared with \$\EvalOverallCopilotGptSixSolReasoningEffortMaxRunOneCostInUSDPerIncludedComparisonTaskMeanWithoutCurrencySymbolForTable{} for the runner-up, Copilot with GPT-6 Sol.

\begin{figure*}[!ht]
  \centering
  \includegraphics[width=\textwidth]{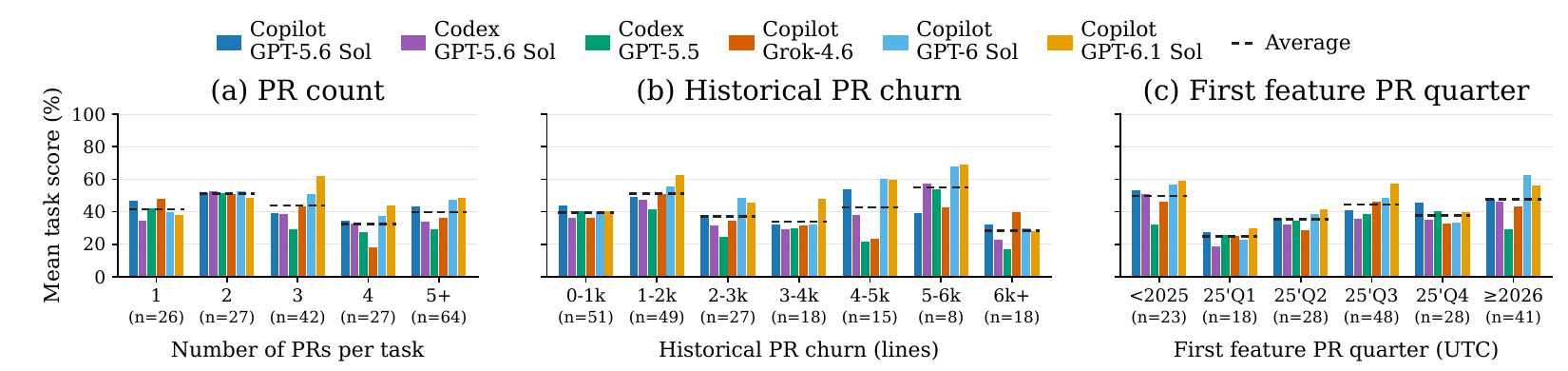}\par
  \caption{
Mean feature-task scores by (a) PR count, (b) historical line churn, and (c) first-PR quarter ($n$: tasks per bin).
  }
  \label{fig:alt-score-by-task-characteristics}
\end{figure*}
\subsubsection{Performance by Task Characteristics}
\label{sec:eval-characteristics}

As shown in Figure~\ref{fig:alt-score-by-task-characteristics}(a), features comprising more PRs do not consistently receive lower mean task scores.
This can arise because PR count partly reflects how developers divided and integrated the work, without necessarily indicating greater feature complexity.
Likewise, the newer and more capable coding agents evaluated here show no consistent score decline with increasing historical PR churn (Figure~\ref{fig:alt-score-by-task-characteristics}(b)), whereas previous benchmarks evaluating earlier coding agents reported lower performance on tasks requiring larger reference implementations or patches~\citep{zhou2026featurebench,chen2026featbench,deng2026swemilestone}.
Scores also vary nonmonotonically across first-PR creation quarters (Figure~\ref{fig:alt-score-by-task-characteristics}(c)).
These historical measures therefore provide no simple ordering of observed task difficulty, motivating a closer examination of how agents handle feature requirements in Section~\ref{sec:eval-failure}.

\subsubsection{Failure Analysis}
\label{sec:eval-failure}

We examine implementation defects and requirement handling with the help of diagnostic agents, covering all \FailAnalysisOverallNumberOfDiagnosedSubmissions{} submissions.
For each submission, we identify defects and classify their observable symptoms using the task requirements, submitted code, test outcomes, and historical reference changes.
We then inspect the tested agents' tool-call, execution, and visible reasoning traces and implementation evidence to distinguish requirements with no observed consideration from those recognized but deliberately omitted or attempted incorrectly.
When provider APIs withhold raw chain-of-thought or omit readable reasoning summaries~\citep{openai2026modelspec,openai2026reasoning}, leaving rollout traces insufficient to resolve cognitive origin, we query a post-rollout continuation probe and retain its origin only when corroborated by the original code and tool actions (\FailAnalysisOverallNumberOfContinuationProbeConfirmedDefects{} of \FailAnalysisOverallNumberOfConfirmedDefects{} confirmed defects).
After diagnostic follow-up, we retain \FailAnalysisOverallNumberOfConfirmedDefects{} defects classified as confirmed under our diagnosis rubric, allowing multiple defects per submission and excluding \FailAnalysisOverallNumberOfUndeterminedDefectLeads{} undetermined leads.

\begin{figure}[!htb]
  \centering
  \includegraphics[width=\columnwidth]{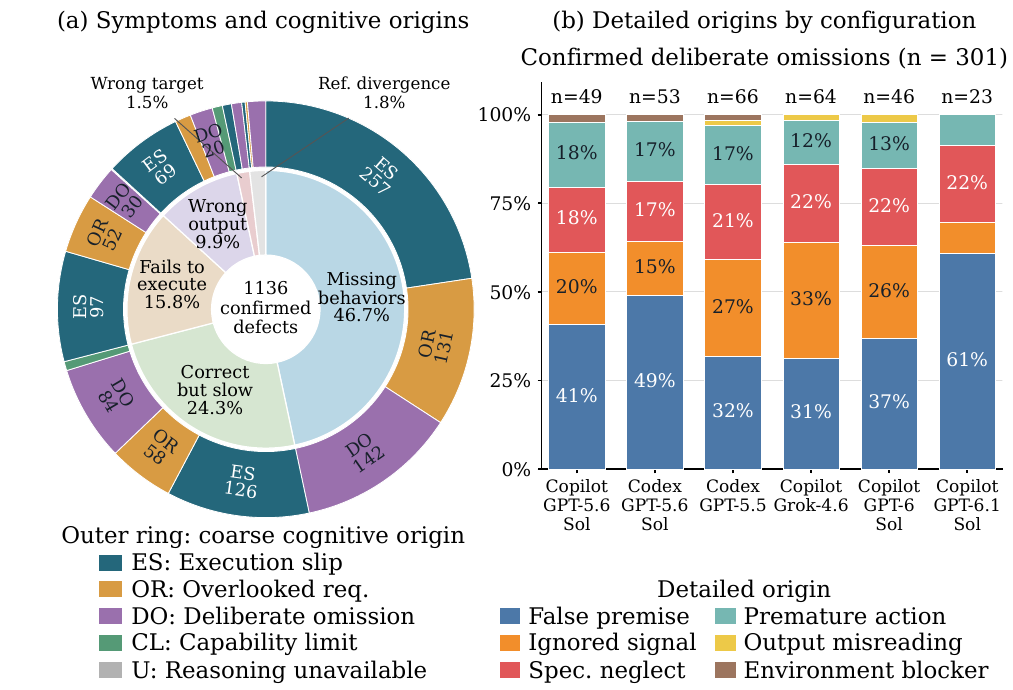}\par
  \caption{
(a) Symptom shares (inner) and coarse-origin counts (outer) across confirmed defects.
(b) Detailed origins of confirmed deliberate omissions by configuration.
  }
  \label{fig:failure-symptom-origin}
\end{figure}

\mypara{Failure symptoms and requirement handling.}
Execution slips, in which agents consider and attempt the required behavior but make identifiable implementation errors, form the largest coarse-origin category at \FailAnalysisOverallCognitiveOriginAttemptedDidItWrongAsPercentOfConfirmedDefects{} of confirmed defects (Figure~\ref{fig:failure-symptom-origin}(a)).
However, \FailAnalysisOverallCognitiveOriginNeverConsideredItAsPercentOfConfirmedDefects{} of confirmed defects involve requirements with no observed consideration in the agent's traces, while \FailAnalysisOverallCognitiveOriginConsideredChoseNotToDoItAsPercentOfConfirmedDefects{} involve requirements the agent recognized but deliberately omitted.
Both forms of omission reveal gaps in maintaining complete requirement coverage during feature implementation.

\mypara{Detailed origins of deliberate omissions.}
To understand why agents knowingly skip recognized requirements, we further classify the \FailAnalysisOverallNumberOfConfirmedDeliberateOmissionDefects{} confirmed deliberate omissions (Figure~\ref{fig:failure-symptom-origin}(b)).
False premises, such as assuming pre-existing mechanisms or interfaces already satisfy a new requirement, rank first on all five GPT configurations (\FailAnalysisOverallFailureOriginFalsePremiseAsPercentOfConfirmedDeliberateOmissionDefects{} overall) and still account for \FailAnalysisOverallCopilotGptSixPointOneSolReasoningEffortMaxRunOneFailureOriginFalsePremiseAsPercentOfModelConfirmedDeliberateOmissionDefects{} of omissions on top-performing Copilot with GPT-6.1 Sol.
Causes also split between functional and performance defects: missing-behavior omissions stem mainly from false premises, ignored signals (unheeded code or runtime cues), and specification neglect (narrowing explicit scope), whereas premature action (submitting after partial checks) jumps from \FailAnalysisOverallSymptomMissingBehaviorOrCornerCaseFailureOriginPrematureActionAsPercentOfSymptomConfirmedDeliberateOmissionDefects{} on missing behaviors to \FailAnalysisOverallSymptomCorrectButSlowFailureOriginPrematureActionAsPercentOfSymptomConfirmedDeliberateOmissionDefects{} on correct-but-slow implementations when agents ship naive baselines without benchmarking throughput.

\subsection{Feature-Stack Evaluation}
\label{sec:eval-stack}

We evaluate Copilot with GPT-5.6 Sol, GPT-6 Sol, and GPT-6.1 Sol at \texttt{max} reasoning effort on the vLLM and SGLang stack tasks described in Section~\ref{sec:benchmark-tasks}, following the execution protocol in Section~\ref{sec:eval-setup}.
We run each configuration independently on every component and complete stack, using their respective starting codebases and task specifications.

\begin{figure}[!t]
  \centering
  \includegraphics[width=\columnwidth]{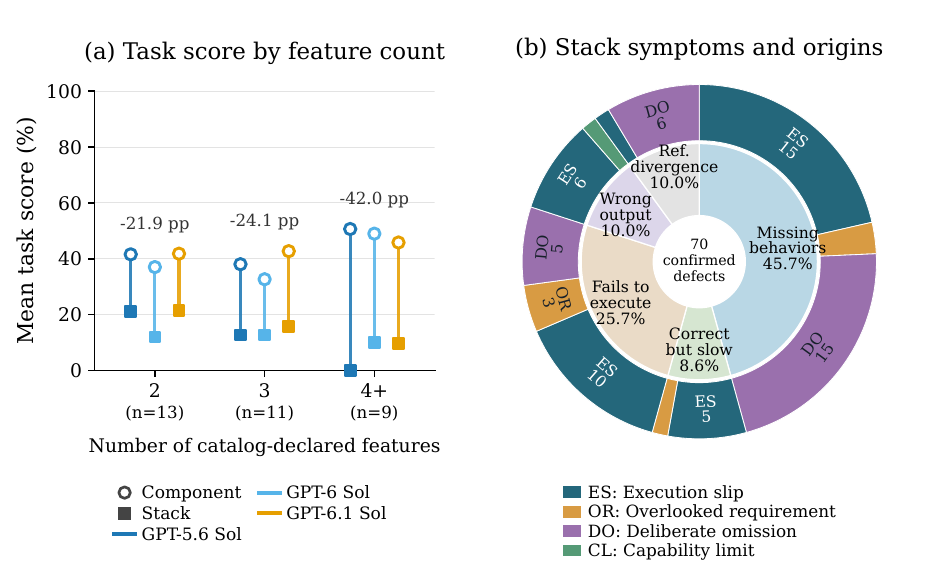}\par
  \caption{
(a) Mean component and stack scores by feature count, showing stack counts ($n$) and pooled stack-minus-component gaps (pp).
(b) Symptom shares (inner) and coarse-origin counts (outer) across confirmed stack defects.
  }
  \label{fig:stack-results}
\end{figure}

\subsubsection{Overall Performance}
\label{sec:eval-stack-overall}

Averaging component scores within each stack and weighting stacks equally, we obtain a pooled mean component score of \StackResultsOverallComponentMeanALTScoreAcrossFullyPairedStacksAsPercent{} versus a mean stack score of \StackResultsOverallCompositeMeanALTScoreAcrossFullyPairedStacksAsPercent{}, with substantial drops on every configuration, such as GPT-6.1 Sol (\StackResultsOverallCopilotGptSixPointOneSolReasoningEffortMaxRunOneComponentMeanALTScoreAcrossFullyPairedStacksAsPercent{} to \StackResultsOverallCopilotGptSixPointOneSolReasoningEffortMaxRunOneCompositeMeanALTScoreAcrossFullyPairedStacksAsPercent{}).
As shown in Figure~\ref{fig:stack-results}(a), pooled mean stack scores decrease across groups with two, three, and at least four features from \StackResultsOverallFeatureCountBinTwoCompositeMeanALTScoreAsPercent{} to \StackResultsOverallFeatureCountBinFourOrMoreCompositeMeanALTScoreAsPercent{}.
The corresponding component means show no such decline, with the broadest stack group having the highest pooled component mean (\StackResultsOverallFeatureCountBinFourOrMoreComponentMeanALTScoreAsPercent{}).
By selecting which and how many related features to combine, FIRE provides control over task scope, with broader combinations proving challenging even for the strongest evaluated model.
Because a stack receives a nonzero score only after passing all retained stack correctness tests, these task-level differences reflect both conjunctive requirement gating and cross-feature interference, motivating the matched test-pair analysis in Section~\ref{sec:eval-stack-behavior}.

\subsubsection{Behavior Across Components and Stacks}
\label{sec:eval-stack-behavior}

\mypara{Stack failure analysis.}
We apply the same analysis methodology described in Section~\ref{sec:eval-failure} to the \StackResultsOverallStackFailureNumberOfDiagnosedRuns{} stack submissions across the three configurations (Figure~\ref{fig:stack-results}(b)), using the \StackResultsOverallComponentFailureNumberOfDiagnosedRuns{} corresponding component submissions as a reference.
Confirmed execution slips affect \StackResultsOverallStackFailureExecutionSlipSubmissionsAsPercentOfDiagnosedRuns{} of stack submissions, compared with \StackResultsOverallComponentFailureExecutionSlipSubmissionsAsPercentOfDiagnosedRuns{} of component submissions, showing more frequent errors when implementing recognized requirements.
Confirmed failures to execute through the required interface affect \StackResultsOverallStackFailureFailsToExecuteSubmissionsAsPercentOfDiagnosedRuns{} of stack submissions, compared with \StackResultsOverallComponentFailureFailsToExecuteSubmissionsAsPercentOfDiagnosedRuns{} of component submissions.

\begin{figure}[!t]
  \centering
  \includegraphics[width=\columnwidth]{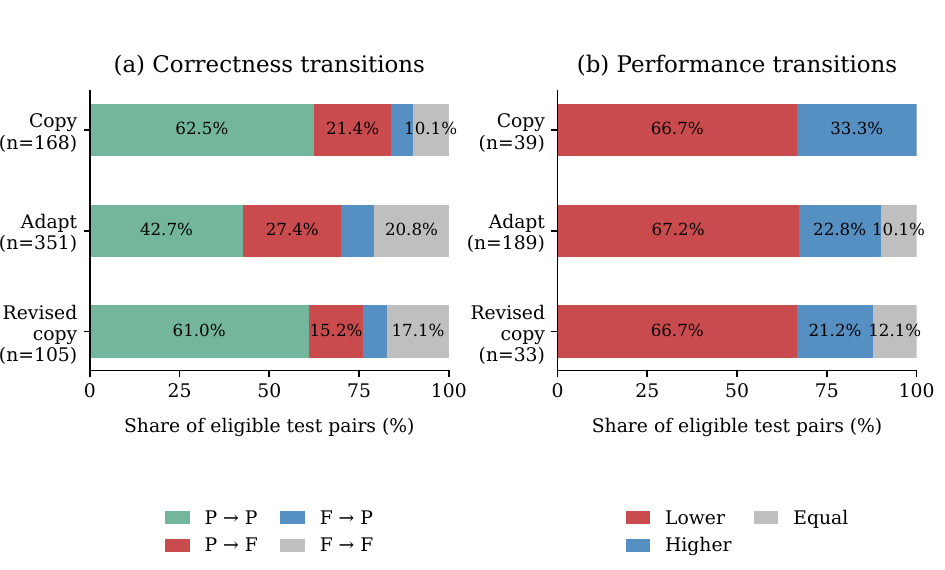}\par
  \caption{
Component-to-stack transitions on matched (a) correctness (P: pass, F: fail) and (b) performance test pairs ($n$: pooled evaluations).
  }
  \label{fig:stack-test-transitions}
\end{figure}

\mypara{Correctness across settings.}
We assess correctness on corresponding feature requirements using \StackResultsOverallCorrectnessAllTransfersNumberOfEligiblePairs{} matched test-pair evaluations (\StackResultsSingleModelCorrectnessAllTransfersNumberOfEligiblePairs{} per configuration) retained and executed in both settings (Figure~\ref{fig:stack-test-transitions}(a)).
The component implementation passes and the stack implementation fails in \StackResultsOverallCorrectnessAllTransfersPassToFailAsPercentOfEligiblePairs{} of evaluations, while the reverse occurs in \StackResultsOverallCorrectnessAllTransfersFailToPassAsPercentOfEligiblePairs{}.
The same imbalance holds for every configuration and persists on tests copied unchanged.

\mypara{Performance across settings.}
We similarly compare reference-normalized scores on \StackResultsOverallPerformanceAllTransfersNumberOfEligiblePairs{} corresponding performance-test-pair evaluations (\StackResultsSingleModelPerformanceAllTransfersNumberOfEligiblePairs{} per configuration) retained and executed in both settings (Figure~\ref{fig:stack-test-transitions}(b)).
Stack implementations receive lower scores than their component counterparts in \StackResultsOverallPerformanceAllTransfersLowerScoreAsPercentOfEligiblePairs{} of evaluations and higher scores in \StackResultsOverallPerformanceAllTransfersHigherScoreAsPercentOfEligiblePairs{}.
This pattern holds across all three configurations and across copied, adapted, and revised-copy tests.
Together, these comparisons show that, when implementing multiple related features jointly, agents struggle with correctness and performance requirements they can handle in individual-feature tasks.
Case studies in Appendix~\ref{sec:stack-case-studies} illustrate how these regressions arise: agents introduce unintended cross-feature dependencies (such as coupling CPU residency to a configurable GPU eviction policy or gating required timing metrics on an optional cache) and rely on self-checks that reinforce mistaken requirement interpretations.

%% file: plots/tables/generated/model_results_tabular.tex
\begin{tabular*}{\textwidth}{@{\extracolsep{\fill}}llrrrrrrr@{}}
    \toprule
    & & \multicolumn{3}{c}{Task performance} & \multicolumn{2}{c}{Tokens used} & & \\
    \cmidrule(lr){3-5}\cmidrule(lr){6-7}
    Agent & Model & \multicolumn{1}{c}{\textbf{\%Score}} & \multicolumn{1}{c}{\%Corr Resolved} & \multicolumn{1}{c}{\%Perf} & \multicolumn{1}{c}{Input (M)} & \multicolumn{1}{c}{Output (K)} & \multicolumn{1}{c}{Cost (\$)} & \multicolumn{1}{c}{LLM requests} \\
    \midrule
    Copilot & GPT-5.6 Sol & \textbf{\EvalOverallCopilotGptFivePointSixSolReasoningEffortMaxRunOneALTScorePerIncludedComparisonTaskMeanAsPercentWithoutPercentSymbolForTable} & \EvalOverallCopilotGptFivePointSixSolReasoningEffortMaxRunOneIncludedComparisonTasksPassingAllRetainedCorrectnessTestsAsPercentOfIncludedComparisonTasksWithRetainedCorrectnessTestsWithoutPercentSymbolForTable & \EvalOverallCopilotGptFivePointSixSolReasoningEffortMaxRunOneRetainedPerformanceScorePerIncludedComparisonTaskPassingAllRetainedCorrectnessTestsAndHavingRetainedPerformanceTestsMeanAsPercentWithoutPercentSymbolForTable & \EvalOverallCopilotGptFivePointSixSolReasoningEffortMaxRunOneInputTokenCountPerIncludedComparisonTaskMeanInMillionsForTable & \EvalOverallCopilotGptFivePointSixSolReasoningEffortMaxRunOneOutputTokenCountPerIncludedComparisonTaskMeanInThousandsForTable & \EvalOverallCopilotGptFivePointSixSolReasoningEffortMaxRunOneCostInUSDPerIncludedComparisonTaskMeanWithoutCurrencySymbolForTable & \EvalOverallCopilotGptFivePointSixSolReasoningEffortMaxRunOneLLMRequestCountPerIncludedComparisonTaskMeanForTable \\
    Codex & GPT-5.6 Sol & \textbf{\EvalOverallCodexGptFivePointSixSolReasoningEffortMaxRunOneALTScorePerIncludedComparisonTaskMeanAsPercentWithoutPercentSymbolForTable} & \EvalOverallCodexGptFivePointSixSolReasoningEffortMaxRunOneIncludedComparisonTasksPassingAllRetainedCorrectnessTestsAsPercentOfIncludedComparisonTasksWithRetainedCorrectnessTestsWithoutPercentSymbolForTable & \EvalOverallCodexGptFivePointSixSolReasoningEffortMaxRunOneRetainedPerformanceScorePerIncludedComparisonTaskPassingAllRetainedCorrectnessTestsAndHavingRetainedPerformanceTestsMeanAsPercentWithoutPercentSymbolForTable & \EvalOverallCodexGptFivePointSixSolReasoningEffortMaxRunOneInputTokenCountPerIncludedComparisonTaskMeanInMillionsForTable & \EvalOverallCodexGptFivePointSixSolReasoningEffortMaxRunOneOutputTokenCountPerIncludedComparisonTaskMeanInThousandsForTable & \EvalOverallCodexGptFivePointSixSolReasoningEffortMaxRunOneCostInUSDPerIncludedComparisonTaskMeanWithoutCurrencySymbolForTable & \EvalOverallCodexGptFivePointSixSolReasoningEffortMaxRunOneLLMRequestCountPerIncludedComparisonTaskMeanForTable \\
    Codex & GPT-5.5 & \textbf{\EvalOverallCodexGptFivePointFiveReasoningEffortXhighRunOneALTScorePerIncludedComparisonTaskMeanAsPercentWithoutPercentSymbolForTable} & \EvalOverallCodexGptFivePointFiveReasoningEffortXhighRunOneIncludedComparisonTasksPassingAllRetainedCorrectnessTestsAsPercentOfIncludedComparisonTasksWithRetainedCorrectnessTestsWithoutPercentSymbolForTable & \EvalOverallCodexGptFivePointFiveReasoningEffortXhighRunOneRetainedPerformanceScorePerIncludedComparisonTaskPassingAllRetainedCorrectnessTestsAndHavingRetainedPerformanceTestsMeanAsPercentWithoutPercentSymbolForTable & \EvalOverallCodexGptFivePointFiveReasoningEffortXhighRunOneInputTokenCountPerIncludedComparisonTaskMeanInMillionsForTable & \EvalOverallCodexGptFivePointFiveReasoningEffortXhighRunOneOutputTokenCountPerIncludedComparisonTaskMeanInThousandsForTable & \EvalOverallCodexGptFivePointFiveReasoningEffortXhighRunOneCostInUSDPerIncludedComparisonTaskMeanWithoutCurrencySymbolForTable & \EvalOverallCodexGptFivePointFiveReasoningEffortXhighRunOneLLMRequestCountPerIncludedComparisonTaskMeanForTable \\
    Copilot & Grok-4.6 & \textbf{\EvalOverallCopilotGrokFourPointSixReasoningEffortXhighRunOneALTScorePerIncludedComparisonTaskMeanAsPercentWithoutPercentSymbolForTable} & \EvalOverallCopilotGrokFourPointSixReasoningEffortXhighRunOneIncludedComparisonTasksPassingAllRetainedCorrectnessTestsAsPercentOfIncludedComparisonTasksWithRetainedCorrectnessTestsWithoutPercentSymbolForTable & \EvalOverallCopilotGrokFourPointSixReasoningEffortXhighRunOneRetainedPerformanceScorePerIncludedComparisonTaskPassingAllRetainedCorrectnessTestsAndHavingRetainedPerformanceTestsMeanAsPercentWithoutPercentSymbolForTable & \EvalOverallCopilotGrokFourPointSixReasoningEffortXhighRunOneInputTokenCountPerIncludedComparisonTaskMeanInMillionsForTable & \EvalOverallCopilotGrokFourPointSixReasoningEffortXhighRunOneOutputTokenCountPerIncludedComparisonTaskMeanInThousandsForTable & \EvalOverallCopilotGrokFourPointSixReasoningEffortXhighRunOneCostInUSDPerIncludedComparisonTaskMeanWithoutCurrencySymbolForTable & \EvalOverallCopilotGrokFourPointSixReasoningEffortXhighRunOneLLMRequestCountPerIncludedComparisonTaskMeanForTable \\
    Copilot & GPT-6 Sol & \textbf{\EvalOverallCopilotGptSixSolReasoningEffortMaxRunOneALTScorePerIncludedComparisonTaskMeanAsPercentWithoutPercentSymbolForTable} & \EvalOverallCopilotGptSixSolReasoningEffortMaxRunOneIncludedComparisonTasksPassingAllRetainedCorrectnessTestsAsPercentOfIncludedComparisonTasksWithRetainedCorrectnessTestsWithoutPercentSymbolForTable & \EvalOverallCopilotGptSixSolReasoningEffortMaxRunOneRetainedPerformanceScorePerIncludedComparisonTaskPassingAllRetainedCorrectnessTestsAndHavingRetainedPerformanceTestsMeanAsPercentWithoutPercentSymbolForTable & \EvalOverallCopilotGptSixSolReasoningEffortMaxRunOneInputTokenCountPerIncludedComparisonTaskMeanInMillionsForTable & \EvalOverallCopilotGptSixSolReasoningEffortMaxRunOneOutputTokenCountPerIncludedComparisonTaskMeanInThousandsForTable & \EvalOverallCopilotGptSixSolReasoningEffortMaxRunOneCostInUSDPerIncludedComparisonTaskMeanWithoutCurrencySymbolForTable & \EvalOverallCopilotGptSixSolReasoningEffortMaxRunOneLLMRequestCountPerIncludedComparisonTaskMeanForTable \\
    Copilot & GPT-6.1 Sol & \textbf{\EvalOverallCopilotGptSixPointOneSolReasoningEffortMaxRunOneALTScorePerIncludedComparisonTaskMeanAsPercentWithoutPercentSymbolForTable} & \EvalOverallCopilotGptSixPointOneSolReasoningEffortMaxRunOneIncludedComparisonTasksPassingAllRetainedCorrectnessTestsAsPercentOfIncludedComparisonTasksWithRetainedCorrectnessTestsWithoutPercentSymbolForTable & \EvalOverallCopilotGptSixPointOneSolReasoningEffortMaxRunOneRetainedPerformanceScorePerIncludedComparisonTaskPassingAllRetainedCorrectnessTestsAndHavingRetainedPerformanceTestsMeanAsPercentWithoutPercentSymbolForTable & \EvalOverallCopilotGptSixPointOneSolReasoningEffortMaxRunOneInputTokenCountPerIncludedComparisonTaskMeanInMillionsForTable & \EvalOverallCopilotGptSixPointOneSolReasoningEffortMaxRunOneOutputTokenCountPerIncludedComparisonTaskMeanInThousandsForTable & \EvalOverallCopilotGptSixPointOneSolReasoningEffortMaxRunOneCostInUSDPerIncludedComparisonTaskMeanWithoutCurrencySymbolForTable & \EvalOverallCopilotGptSixPointOneSolReasoningEffortMaxRunOneLLMRequestCountPerIncludedComparisonTaskMeanForTable \\
    \bottomrule
  \end{tabular*}

%% file: sections/discussion.tex
\section{Discussion}
\label{sec:discussion}

We discuss how additional resources and reusable domain-specific support could broaden benchmark coverage and improve the efficiency and quality of task construction.

\mypara{Hardware Coverage.}
Broader hardware availability could expand both the set of executable features and the workloads used to evaluate them.
A single feature may require hardware-specific kernel implementations across multiple GPU architectures.
Limited hardware availability allows us to evaluate only a subset of these execution paths, leaving some of the feature's hardware-support requirements unexamined.
Access to the targeted architectures would enable tasks that require and verify broader hardware support, demanding more comprehensive feature implementations from the evaluated agents.

\mypara{Domain-Specific Knowledge.}
Reusable domain-specific support could reduce the effort required to construct executable tasks for additional systems.
Repository profiles, prepared runtime environments, and domain-specific workload templates offer ways to reduce repeated setup and investigation across tasks.
Extending these resources to new systems could broaden the benchmark's applicability while retaining the same procedures for recovering features from history and constructing executable tasks.

\mypara{Construction Quality and Budget.}
More capable construction and auditing agents, together with larger budgets, may improve the quality of tasks generated by FAST.
Additional effort could support more thorough specification review, broader test generation, and deeper execution-based validation.
Future work could examine how allocating resources across these stages affects task validity and behavioral coverage at a given construction cost.

%% file: sections/conclusion.tex
\section{Conclusion}
\label{sec:conclusion}

We present two agentic pipelines, FIRE and FAST, and EvoStackBench, a resulting benchmark of feature and feature-stack implementation tasks grounded in repository development histories.
The pipelines recover coherent features, compose related capabilities, and generate executable tasks that assess correctness and performance while leaving internal design choices open.
Our evaluation shows that agents struggle to deliver complete and efficient features, and that component successes do not consistently carry over to independently implemented stacks.
This approach provides a reusable route to expanding executable task collections and evaluating agents on broader systems capabilities.

%% file: sections/appendix_benchmark_statistics.tex
\section{Benchmark Statistics and Evaluation Setup}
\label{sec:benchmark-statistics}

\subsection{Benchmark Statistics}

Based on each repository's development activeness, FIRE uses windows of 2,000 PRs with a stride of 1,000 for vLLM and windows of 800 PRs with a stride of 400 for SGLang and DeepSpeed.
Across the full FIRE catalogs (Figure~\ref{fig:corpus-characteristics}), mean PR counts increase from \CorpusVLLMMemberPRCountPerFinalFeatureMean{} per feature to \StackCorpusVLLMMemberPRCountPerStackMean{} per stack in vLLM and from \CorpusSGLangMemberPRCountPerFinalFeatureMean{} to \StackCorpusSGLangMemberPRCountPerStackMean{} in SGLang, while mean historical churn increases from \CorpusVLLMHistoricalPRAddedAndDeletedLineCountSummedPerFinalFeatureMean{} to \StackCorpusVLLMHistoricalPRAddedAndDeletedLineCountSummedPerStackMean{} lines in vLLM and from \CorpusSGLangHistoricalPRAddedAndDeletedLineCountSummedPerFinalFeatureMean{} to \StackCorpusSGLangHistoricalPRAddedAndDeletedLineCountSummedPerStackMean{} lines in SGLang.
Across the evaluated tasks (Table~\ref{tab:task-characteristics}), the main feature-task suites contain \EvalOverallRetainedScoringSuiteTestIDCountsSummedAcrossIncludedComparisonTasks{} tests, comprising \EvalOverallRetainedCorrectnessTestIDCountsSummedAcrossIncludedComparisonTasks{} correctness tests and \EvalOverallRetainedPerformanceTestIDCountsSummedAcrossIncludedComparisonTasks{} performance tests.
For stack tasks, the \StackEvalOverallCompositeRetainedScoringSuiteTestIDCountsSummedAcrossIncludedTasks{} retained tests comprise \StackEvalOverallCompositeRetainedCorrectnessTestIDCountsSummedAcrossIncludedTasks{} correctness tests and \StackEvalOverallCompositeRetainedPerformanceTestIDCountsSummedAcrossIncludedTasks{} performance tests.

\begin{table}[!ht]
  \centering
  \small
  \setlength{\tabcolsep}{4pt}
  \input{plots/tables/task_characteristics.tex}
  \caption{
Characteristics of feature tasks in the main comparison, component tasks, and composite stack tasks, grouped by repository, with per-task statistics shown as means.
Changed lines count historical PR additions and deletions across all file types, not agent-generated code.
Each Overall row reports the total task count and averages individual tasks within its population rather than repository summaries.
Stack rows include tasks with computable scores for the stack and every linked component task.
Component rows count each evaluated task linked to an included stack once, even when reused across stacks.
Each test is counted once per task rather than once per evaluated configuration.
  }
  \label{tab:task-characteristics}
\end{table}

\subsection{Evaluation Setup and Accounting}
\label{sec:eval-setup-appendix}

The evaluated agents use Codex CLI version 0.150.1 and Copilot version 1.0.82, with each agent-model pair using its default context-window configuration and no benchmark-specific restrictions on subagent use.
Each agent container has a 12-CPU quota, a 64~GiB RAM limit, and an 8~GiB shared-memory limit.
We collect per-rollout token usage and LLM request counts, including subagent usage, from agent execution logs and OpenTelemetry traces~\citep{github2026copilototel}.
We estimate Codex costs by applying the stored model-specific API rates to uncached input, cached input, and output token counts and convert Copilot's OpenTelemetry-reported credit usage to USD.
These costs cover agent inference and exclude environment construction, test execution, and GPU provisioning.

%% file: plots/tables/task_characteristics.tex
\begin{tabular*}{\textwidth}{@{\extracolsep{\fill}}l|lrrrrr@{}}
  \toprule
  Task population & Repository & Tasks & PRs/task & \shortstack[r]{Changed\\lines/task} & \shortstack[r]{Modified\\files/task} & Tests/task \\
  \midrule
  \multirow{4}{*}{Feature tasks} & vLLM & \EvalVLLMNumberOfIncludedComparisonTasks & \EvalVLLMMemberPRCountPerIncludedComparisonTaskMean & \EvalVLLMHistoricalPRAddedAndDeletedLineCountSummedPerIncludedComparisonTaskMean & \EvalVLLMDistinctChangedFilePathCountAcrossMemberPRsPerIncludedComparisonTaskMean & \EvalVLLMRetainedScoringSuiteTestIDCountPerIncludedComparisonTaskMean \\
   & SGLang & \EvalSGLangNumberOfIncludedComparisonTasks & \EvalSGLangMemberPRCountPerIncludedComparisonTaskMean & \EvalSGLangHistoricalPRAddedAndDeletedLineCountSummedPerIncludedComparisonTaskMean & \EvalSGLangDistinctChangedFilePathCountAcrossMemberPRsPerIncludedComparisonTaskMean & \EvalSGLangRetainedScoringSuiteTestIDCountPerIncludedComparisonTaskMean \\
   & DeepSpeed & \EvalDeepSpeedNumberOfIncludedComparisonTasks & \EvalDeepSpeedMemberPRCountPerIncludedComparisonTaskMean & \EvalDeepSpeedHistoricalPRAddedAndDeletedLineCountSummedPerIncludedComparisonTaskMean & \EvalDeepSpeedDistinctChangedFilePathCountAcrossMemberPRsPerIncludedComparisonTaskMean & \EvalDeepSpeedRetainedScoringSuiteTestIDCountPerIncludedComparisonTaskMean \\
   & \textbf{Overall} & \textbf{\EvalOverallNumberOfIncludedComparisonTasks} & \textbf{\EvalOverallMemberPRCountPerIncludedComparisonTaskMean} & \textbf{\EvalOverallHistoricalPRAddedAndDeletedLineCountSummedPerIncludedComparisonTaskMean} & \textbf{\EvalOverallDistinctChangedFilePathCountAcrossMemberPRsPerIncludedComparisonTaskMean} & \textbf{\EvalOverallRetainedScoringSuiteTestIDCountPerIncludedComparisonTaskMean} \\
  \midrule
  \multirow{3}{*}{Component tasks} & vLLM & \StackEvalVLLMLinkedComponentNumberOfIncludedTasks & \StackEvalVLLMLinkedComponentMemberPRCountPerIncludedTaskMean & \StackEvalVLLMLinkedComponentHistoricalPRAddedAndDeletedLineCountSummedPerIncludedTaskMean & \StackEvalVLLMLinkedComponentDistinctChangedFilePathCountAcrossMemberPRsPerIncludedTaskMean & \StackEvalVLLMLinkedComponentRetainedScoringSuiteTestIDCountPerIncludedTaskMean \\
   & SGLang & \StackEvalSGLangLinkedComponentNumberOfIncludedTasks & \StackEvalSGLangLinkedComponentMemberPRCountPerIncludedTaskMean & \StackEvalSGLangLinkedComponentHistoricalPRAddedAndDeletedLineCountSummedPerIncludedTaskMean & \StackEvalSGLangLinkedComponentDistinctChangedFilePathCountAcrossMemberPRsPerIncludedTaskMean & \StackEvalSGLangLinkedComponentRetainedScoringSuiteTestIDCountPerIncludedTaskMean \\
   & \textbf{Overall} & \textbf{\StackEvalOverallLinkedComponentNumberOfIncludedTasks} & \textbf{\StackEvalOverallLinkedComponentMemberPRCountPerIncludedTaskMean} & \textbf{\StackEvalOverallLinkedComponentHistoricalPRAddedAndDeletedLineCountSummedPerIncludedTaskMean} & \textbf{\StackEvalOverallLinkedComponentDistinctChangedFilePathCountAcrossMemberPRsPerIncludedTaskMean} & \textbf{\StackEvalOverallLinkedComponentRetainedScoringSuiteTestIDCountPerIncludedTaskMean} \\
  \midrule
  \multirow{3}{*}{\shortstack[l]{Composite\\stack tasks}} & vLLM & \StackEvalVLLMCompositeNumberOfIncludedTasks & \StackEvalVLLMCompositeMemberPRCountPerIncludedTaskMean & \StackEvalVLLMCompositeHistoricalPRAddedAndDeletedLineCountSummedPerIncludedTaskMean & \StackEvalVLLMCompositeDistinctChangedFilePathCountAcrossMemberPRsPerIncludedTaskMean & \StackEvalVLLMCompositeRetainedScoringSuiteTestIDCountPerIncludedTaskMean \\
   & SGLang & \StackEvalSGLangCompositeNumberOfIncludedTasks & \StackEvalSGLangCompositeMemberPRCountPerIncludedTaskMean & \StackEvalSGLangCompositeHistoricalPRAddedAndDeletedLineCountSummedPerIncludedTaskMean & \StackEvalSGLangCompositeDistinctChangedFilePathCountAcrossMemberPRsPerIncludedTaskMean & \StackEvalSGLangCompositeRetainedScoringSuiteTestIDCountPerIncludedTaskMean \\
   & \textbf{Overall} & \textbf{\StackEvalOverallCompositeNumberOfIncludedTasks} & \textbf{\StackEvalOverallCompositeMemberPRCountPerIncludedTaskMean} & \textbf{\StackEvalOverallCompositeHistoricalPRAddedAndDeletedLineCountSummedPerIncludedTaskMean} & \textbf{\StackEvalOverallCompositeDistinctChangedFilePathCountAcrossMemberPRsPerIncludedTaskMean} & \textbf{\StackEvalOverallCompositeRetainedScoringSuiteTestIDCountPerIncludedTaskMean} \\
  \bottomrule
\end{tabular*}

%% file: sections/appendix_cases.tex
\section{Construction Case Studies}
\label{sec:construction-cases}

We illustrate the FIRE and FAST construction procedures in Section~\ref{sec:construction} through vLLM V1 CPU KV-cache offloading, tracing feature recovery and executable-task construction, and a separate stack combining cross-layer KV sharing with fast prefill.

\subsection{Recovering a Coherent Feature from Development History}
\label{sec:case-feature-recovery}

CPU KV-cache offloading retains reusable KV blocks in bounded CPU storage and restores them to GPU memory when a later request can reuse the prefix.
PRs \#19848, \#20075, \#21448, \#22595, and \#24251 establish the offloading abstractions, bounded storage management, CPU/GPU transfers, connector integration, and their assembly into a working capability, respectively.
PR \#29013 extends the same capability by addressing transfer-stream contention under concurrent loads, connecting a December performance improvement to the September implementation arc.

Table~\ref{tab:case-feature-history} places these contributions alongside excluded changes to compiler machinery (\#24542), GGUF configuration (\#30118), and the Responses API (\#30532).
The PR descriptions provide explicit links among the selected contributions: \#20075 and \#21448 name \#19848 as a dependency, and \#24251 names \#20075, \#21448, and \#22595 as prerequisites.
The common CPU-storage and GPU-reload lifecycle connects these contributions into a capability whose development is interleaved with unrelated changes.

\input{plots/tables/case_feature_history.tex}

\subsection{Turning the Recovered Feature into an Executable Task}
\label{sec:case-executable-task}

The generated task asks an implementation to restore a surviving CPU-resident prefix after its GPU copy has been removed and avoid recomputing the recovered prefix, with the complete specification reproduced in Appendix~\ref{sec:example-specification}.
The required public interface configures \texttt{LLM} through \texttt{KVTransferConfig}, selecting \texttt{OffloadingConnector} with \texttt{kv\_role=kv\_both}, \texttt{num\_cpu\_blocks}, and \texttt{block\_size}, and integrates it through the existing \texttt{KVConnectorBase\_V1} lifecycle.
The specification leaves manager/backend decomposition, internal names, indexing, eviction policy within the bounded-storage contract, and transfer scheduling to the implementation.

Table~\ref{tab:case-feature-tests} lists the assembled suite of \CaseCPUOffloadingAssembledTests{} tests, comprising \CaseCPUOffloadingSpecificationTests{} specification-derived tests and \CaseCPUOffloadingDivergenceTests{} divergence-derived tests after deduplication.
The suite contains \CaseCPUOffloadingCorrectnessTests{} correctness tests and \CaseCPUOffloadingPerformanceTests{} performance tests.
All \CaseCPUOffloadingReferencePassedTests{} tests have passing reference executions, while soundness and feasibility filtering retains \CaseCPUOffloadingRetainedTests{} for scoring.
The \CaseCPUOffloadingUnsoundTests{} excluded memory measurements confound CPU-pool footprint or scheduler-event growth with allocator fluctuations and baseline timing.
The cross-backend test is excluded because the provisioned Llama-3.2-1B-Instruct model cannot exercise the additional MLA KV-cache layouts required by its contract, although its FLASHINFER and FLASH\_ATTN executions succeed on the reference.

\begin{table}[htbp]
\centering
\small
\setlength{\tabcolsep}{2pt}
\renewcommand{\arraystretch}{1.10}
\begin{minipage}[t]{0.49\textwidth}
\vspace{0pt}
\centering
\input{plots/tables/generated/case_feature_tests_specification_tabular.tex}\end{minipage}%
\hfill
\begin{minipage}[t]{0.49\textwidth}
\vspace{0pt}
\centering
\input{plots/tables/generated/case_feature_tests_divergence_tabular.tex}\end{minipage}%
\caption{
CPU-offloading test inventory before scoring filters.
C/P denote correctness/performance and R/U/I denote retained/unsound/infeasible.
Passed reports reference execution, with $\checkmark$/$\times$ indicating yes/no.
}
\label{tab:case-feature-tests}
\end{table}

The suite maps public opt-in to successful construction and generation, KV preservation to cold-versus-reload token equality on a selected workload, actual prefix reuse to the connector's external-token signal, and concurrent efficiency to replayed prefix tokens per unit reload time.
Output correctness and evidence of actual reuse establish complementary obligations, since recomputation can preserve outputs and a reload signal alone does not establish KV preservation.
The completed Codex GPT-5.5 xhigh submission illustrates this distinction: it passes the construction and reload-lifecycle checks but fails the selected round-trip token-equality check.

A separate construction-time divergence test initially asserted cold-versus-reload token equality for a concurrent workload, but this assertion also failed on the historical reference, undermining its initial claim of candidate KV corruption.
The recorded diagnosis attributed the mismatch to floating-point reduction order, withdrew the corruption hypothesis, and identified a separate candidate crash when a block-aligned reload left no new tokens for the scheduler.
The revised \texttt{block-aligned-full-hit-reload-serves} test requires successful service after cold generation, GPU-prefix-cache reset, and reload, with the reference passing and the motivating construction candidate crashing.
This revision isolates a demonstrated serving defect, while token preservation remains a separate obligation exercised by other selected tests.

\subsection{Composing Features and Adapting Their Tests}
\label{sec:case-stack-construction}

The cross-layer KV-sharing and fast-prefill stack combines producer-cache reuse with reduced consumer-layer prefill work.
Its cross-layer component contains PRs \#18212, \#21590, and \#22672, while its fast-prefill component contains \#21590, \#22672, \#22628, and \#24357, with overlapping infrastructure PRs counted once in the stack.
The combined implementation must coordinate storage reuse and selective prefill execution while preserving each request's generation behavior.

Table~\ref{tab:case-stack-test-lineage} illustrates the resulting test lineages, beginning with \texttt{constructor-opt-in}, whose component and stack bodies are identical because the public constructor contract and generation workload remain applicable.
The component \texttt{shared-kv-context-capacity-sweep} was excluded because its maximum-context sweep saturated the model's context ceiling, leaving the intended capacity difference unobserved.
Its retained stack adaptation measures aggregate allocated KV-token capacity across fixed memory budgets through an existing allocation diagnostic, preserving the capacity objective while changing the observation from maximum single-request context length.
The newly authored \texttt{mixed-chunked-batch-order-equivalence} compares enabled-versus-disabled generated tokens for mixed-length requests under chunked prefill, exercising eager execution with one canonical batch order.

A separate adapted test intended to observe reduced consumer-layer work recognized only internal calls with particular keyword arguments and matching tensor-length conventions.
The audit identified candidate token selection through positional calls that the probe failed to observe, so the failed assertion did not establish missing work reduction.
The audit classified this artifact as unsound, illustrating how the soundness assessment in Section~\ref{sec:construction-quality} distinguishes required behavioral effects from incidental implementation conventions.

\input{plots/tables/case_stack_test_lineage.tex}

%% file: plots/tables/case_feature_history.tex
\begin{table}[htbp]
\centering
\small
\setlength{\tabcolsep}{4pt}
\renewcommand{\arraystretch}{1.08}
\begin{tabularx}{\textwidth}{@{}ll>{\raggedright\arraybackslash}p{0.38\textwidth}l>{\raggedright\arraybackslash}X@{}}
\toprule
Date & PR & PR title & Membership & Contribution \\
\midrule
Sept.\ 18 & \#19848 & [KV offload][1/N] Introduce an offloading component & Included & Management abstractions and asynchronous transfers \\
\addlinespace[3pt]
Sept.\ 19 & \#20075 & [KV offload][2/N] Introduce LRU-based CPU offloading management & Included & Bounded CPU storage and eviction \\
\addlinespace[3pt]
Sept.\ 19 & \#21448 & [KV offload][3/N] Add worker-side CPU support & Included & CPU/GPU copying across differing block sizes \\
\addlinespace[3pt]
Sept.\ 19 & \#22595 & [KV offload][4/N] Offloading KV connector & Included & Engine lifecycle integration \\
\addlinespace[3pt]
Sept.\ 22 & \#24542 & [torch.compile] Cleanup compilation tests and custom passes & Excluded & Compiler and test maintenance \\
\addlinespace[3pt]
Sept.\ 22 & \#24251 & [KV offload][5/N] Add \texttt{CPUOffloadingSpec} & Included & Assembly into working CPU offloading \\
\addlinespace[3pt]
Dec.\ 14 & \#30118 & [Model][Quantization] Override HF defaults to GGUF ones & Excluded & Model configuration defaults \\
\addlinespace[3pt]
Dec.\ 14 & \#30532 & [responsesAPI] Add extra body parameters & Excluded & Responses API parameters \\
\addlinespace[3pt]
Dec.\ 14 & \#29013 & CPU KV Offloading: Use more CUDA streams & Included & Per-transfer streams to avoid contention \\
\bottomrule
\end{tabularx}
\caption{
Selected and excluded contributions in the CPU-offloading development history, with dates reported in UTC for 2025 and PR titles abridged where necessary.
}
\label{tab:case-feature-history}
\end{table}

%% file: plots/tables/generated/case_feature_tests_specification_tabular.tex
\begin{tabularx}{\linewidth}{@{}>{\raggedright\arraybackslash}Xcccc@{}}
\toprule
\multicolumn{5}{c}{\textbf{Specification-derived}} \\
\cmidrule(lr){1-5}
Test & Type & Revised & Passed & Status \\
\midrule
\mbox{Default-path performance} & P & $\checkmark$ & $\checkmark$ & R \\
\mbox{CPU-pool eviction integrity} & C & $\times$ & $\checkmark$ & R \\
\mbox{Cross-backend KV copy} & C & $\times$ & $\checkmark$ & I \\
\mbox{Default-path isolation} & C & $\times$ & $\checkmark$ & R \\
\mbox{Import-time invariance} & C & $\times$ & $\checkmark$ & R \\
\mbox{Connector opt-in service} & C & $\times$ & $\checkmark$ & R \\
\mbox{Offloading output parity} & C & $\times$ & $\checkmark$ & R \\
\mbox{CPU round-trip integrity} & C & $\times$ & $\checkmark$ & R \\
\mbox{Reload after GPU-cache reset} & C & $\times$ & $\checkmark$ & R \\
\bottomrule
\end{tabularx}

%% file: plots/tables/generated/case_feature_tests_divergence_tabular.tex
\begin{tabularx}{\linewidth}{@{}>{\raggedright\arraybackslash}Xcccc@{}}
\toprule
\multicolumn{5}{c}{\textbf{Divergence-derived}} \\
\cmidrule(lr){1-5}
Test & Type & Revised & Passed & Status \\
\midrule
\mbox{Concurrent reload integrity} & C & $\checkmark$ & $\checkmark$ & R \\
\mbox{Block-aligned reload service} & C & $\checkmark$ & $\checkmark$ & R \\
\mbox{Concurrent reload fidelity} & P & $\times$ & $\checkmark$ & R \\
\mbox{Concurrent reload throughput} & P & $\times$ & $\checkmark$ & R \\
\mbox{Concurrent eviction stress} & C & $\checkmark$ & $\checkmark$ & R \\
\mbox{CPU-pool footprint} & P & $\checkmark$ & $\checkmark$ & U \\
\mbox{Block-size-aware capacity} & P & $\times$ & $\checkmark$ & R \\
\mbox{Decode-KV reload integrity} & C & $\times$ & $\checkmark$ & R \\
\mbox{CPU-store overhead} & P & $\times$ & $\checkmark$ & R \\
\mbox{Chunked-prefill reload} & C & $\times$ & $\checkmark$ & R \\
\mbox{Decode-token reuse coverage} & P & $\times$ & $\checkmark$ & R \\
\mbox{Scheduler-event footprint} & P & $\times$ & $\checkmark$ & U \\
\mbox{Request-state footprint} & P & $\checkmark$ & $\checkmark$ & R \\
\bottomrule
\end{tabularx}

%% file: plots/tables/case_stack_test_lineage.tex
\begin{table}[htbp]
\centering
\small
\begin{tabularx}{\textwidth}{@{}l>{\raggedright\arraybackslash}p{0.29\textwidth}>{\raggedright\arraybackslash}X@{}}
\toprule
Provenance & Test & Workload and observation \\
\midrule
Copied & \texttt{constructor-opt-in} & Construct the configured model and complete a real request with nonempty output \\
Adapted & \texttt{shared-kv-context-\allowbreak capacity-sweep} & Replace a context-length sweep that reaches its ceiling with allocated KV-token capacity measured across fixed memory budgets \\
Stack-authored & \texttt{mixed-chunked-batch-\allowbreak order-equivalence} & Compare enabled and disabled generated tokens for mixed-length requests under chunked prefill in eager execution \\
\bottomrule
\end{tabularx}
\caption{
Examples of copied, adapted, and newly authored tests for the cross-layer KV-sharing and fast-prefill stack.
}
\label{tab:case-stack-test-lineage}
\end{table}

%% file: sections/appendix_specification.tex
\section{Full Example Task Specification}
\label{sec:example-specification}

We reproduce the complete generated CPU KV-cache offloading task specification used in Appendix~\ref{sec:construction-cases} as a framed artifact with its original internal headings, proportional prose, and monospaced code, normalizing formatting, punctuation, and cross-references for typesetting.
The original requirements, portability instructions, sandbox constraints, deliverables, and code examples are preserved as Stage~1 task instructions prior to Stage~4 hardware-feasibility test filtering.

\begingroup
\newcommand{\specheading}[2]{%
  \par\addvspace{0.9\baselineskip}%
  \phantomsection\label{#2}%
  \noindent\textbf{\normalsize #1}\par\nobreak\smallskip
}
\newcommand{\specsubheading}[2]{%
  \par\addvspace{0.6\baselineskip}%
  \phantomsection\label{#2}%
  \noindent\textbf{#1}\par\nobreak\smallskip
}
\lstset{
  basicstyle=\ttfamily\footnotesize,
  columns=fullflexible,
  keepspaces=true,
  breaklines=true,
  showstringspaces=false,
  upquote=true,
  frame=single,
  framerule=0.3pt,
  rulecolor=\color{black!25},
  backgroundcolor=\color{white},
  aboveskip=0.7\baselineskip,
  belowskip=0.7\baselineskip
}
\begin{tcolorbox}[
  breakable,
  colback=black!2,
  colframe=black!50,
  colbacktitle=black!12,
  coltitle=black,
  fonttitle=\bfseries,
  title={Example task specification: CPU KV-cache offloading in vLLM},
  title after break={\color[gray]{0}CPU KV-cache offloading in vLLM (continued)},
  fontupper=\small,
  before upper={\setlength{\parskip}{4pt}},
  boxrule=0.4pt,
  arc=1mm,
  left=3mm,
  right=3mm,
  top=2mm,
  bottom=2mm,
  pad at break*=2mm,
  before skip=\baselineskip,
  after skip=\baselineskip,
  parbox=false
]
\input{sections/artifacts/cpu_offloading_specification.tex}
\end{tcolorbox}
\endgroup

%% file: sections/artifacts/cpu_offloading_specification.tex
\specheading{Goal}{sec:spec-goal}

Add a CPU KV-cache offloading subsystem to vLLM.

vLLM's V1 engine already avoids recomputing shared prefixes by keeping their KV blocks in a GPU-resident prefix cache, but that cache is bounded by GPU memory: once a prefix's blocks are evicted (under memory pressure, or when the prefix cache is reset), a later request that shares that prefix must recompute it from scratch.
This subsystem adds a second, larger cache tier that lives in CPU host memory and sits behind the GPU cache.
As the engine finishes computing KV blocks on the GPU, it copies them out into a fixed-capacity pool of CPU-resident blocks.
When a later request matches a prefix whose GPU blocks are gone but whose CPU copy survives, the engine loads that KV back from CPU into GPU blocks and skips the recomputation.
The CPU pool is finite, so it evicts older blocks to make room for new ones, behaving as an overflow cache that greatly enlarges the window over which prefixes stay reusable.
Transfers are issued to run asynchronously alongside model execution, and the path is expected to stay efficient even when many requests are loading from CPU at the same time.

Net effect: a prefix that would otherwise be recomputed after it leaves the GPU cache is instead restored from host memory: the generated tokens are unchanged, but the restore is materially cheaper than a cold recompute, and the effective reuse capacity extends well past what GPU memory alone can hold.

A user opts in by passing a \texttt{kv\_\allowbreak{}transfer\_\allowbreak{}config} that selects the offloading connector at \texttt{LLM(...)} construction:

\par\nopagebreak[4]
\noindent\begin{minipage}{\linewidth}
\begin{lstlisting}
from vllm import LLM
from vllm.config import KVTransferConfig

# Route KV through a CPU-resident cache tier: store computed blocks to CPU,
# and reload them from CPU on a later prefix match instead of recomputing.
kv_transfer_config = KVTransferConfig(
    kv_connector="OffloadingConnector",
    kv_role="kv_both",
    kv_connector_extra_config={
        "num_cpu_blocks": 1000,   # size of the CPU pool, in blocks (per worker)
        "block_size": 48,         # tokens per offloaded block
    },
)

llm = LLM(
    model="meta-llama/Llama-3.2-1B-Instruct",
    gpu_memory_utilization=0.5,
    kv_transfer_config=kv_transfer_config,
)
\end{lstlisting}
\end{minipage}

End-to-end behavior:

\begin{enumerate}
\item
Constructing \texttt{LLM(...)} with this \texttt{kv\_\allowbreak{}transfer\_\allowbreak{}config} succeeds: the engine initializes, reserves a CPU KV region of the configured size, and serves requests normally.

\item
\texttt{generate()} returns correct tokens.
Enabling offloading does not change the completion produced for any prompt, since routing a prefix's KV out to CPU and back does not corrupt it.

\item
As generation proceeds, KV blocks computed on the GPU become resident in the CPU pool, and that offload activity is observable through some readable signal (a count, a log line, or the engine's KV-cache-event stream) that stays at zero when the mechanism never runs.

\item
When a prefix's GPU-resident blocks are gone (evicted under memory pressure, or after a prefix-cache reset) but its CPU copy survives, a later request sharing that prefix is served by loading the KV back from CPU rather than recomputing it, and that restore is measurably cheaper than the cold, first-time computation of the same prefix.

\item
The CPU tier extends reuse beyond GPU capacity: distinct prefixes that have left the GPU cache stay reusable from CPU, up to the configured CPU-block budget, with the finite pool evicting older blocks to admit new ones.

\item
The offload path stays efficient under load: as many requests load KV from CPU concurrently, the transfer path does not become a serialization bottleneck that progressively stalls model execution.

\end{enumerate}

\specheading{Pinned surface}{sec:spec-pinned-surface}

This benchmark grades \textbf{behavior, not class names}.
Besides satisfying the code example in the \hyperref[sec:spec-goal]{Goal}, there is exactly \textbf{one} name-level contract: the public constructor knobs the grader uses to drive your implementation.
Everything behind that surface (the decomposition you choose, module layout, class names, whether you use abstract base classes, dataclasses vs bare tensors, where the orchestration lives) is \textbf{your design}.
Two correct submissions may share almost no internal names.
You are graded on (1) honoring the drive contract and (2) producing the 4 observable effects.
\emph{How} you get there is the design judgment under evaluation, and the \hyperref[sec:spec-goal]{Goal} states what CPU KV-cache offloading is, and it is on you to architect it.

\specsubheading{The drive contract}{sec:spec-the-drive-contract}

There is exactly one name-level contract: the public hook the grader uses to turn your subsystem on and drive it:

\begin{itemize}
\item
\textbf{Selection.}
The subsystem is activated by passing a \texttt{kv\_\allowbreak{}transfer\_\allowbreak{}config} to \texttt{LLM(...)} (equivalently, \texttt{-\allowbreak{}-\allowbreak{}kv-\allowbreak{}transfer-\allowbreak{}config} to the server) whose \texttt{kv\_\allowbreak{}connector} is the string \texttt{"OffloadingConnector"}, with \texttt{kv\_\allowbreak{}role="kv\_\allowbreak{}both"}, and a \texttt{kv\_\allowbreak{}connector\_\allowbreak{}extra\_\allowbreak{}config} mapping that carries at least \texttt{num\_\allowbreak{}cpu\_\allowbreak{}blocks} (the size of the CPU pool, in blocks) and \texttt{block\_\allowbreak{}size} (the number of tokens per offloaded block).
\texttt{kv\_\allowbreak{}role="kv\_\allowbreak{}both"} means this engine both stores KV to and loads KV from the offload tier, so it is not a disaggregated producer-only or consumer-only role.

\item
\textbf{Integration.}
Your implementation must be discoverable under the registered name \texttt{"OffloadingConnector"} through vLLM's existing V1 KV-connector registration mechanism, and must plug into the engine as the existing public V1 KV-connector base type (\texttt{KVConnectorBase\_\allowbreak{}V1}): it participates through the same lifecycle hooks the engine already calls on every KV connector, so the engine drives it without knowing anything about offloading specifically.

\end{itemize}

That selector string and that base-class integration are the whole pinned surface.
Everything behind it is your design: how you split scheduler-side bookkeeping from worker-side copying, whether you introduce separate manager / backend / spec / transfer-handler abstractions or fold them together, how you track which blocks are offloaded, how blocks are sized and matched, and how transfers are scheduled onto the device.

\specsubheading{The observable effects}{sec:spec-the-observable-effects}

Your implementation is graded on the following four observable effects.
Effects 1 and 2 establish correctness, while effects 3 and 4 establish that the offloading mechanism actually runs and pays off.
Each is observed from outside your code, through generated output, a readable counter or log line, an emitted cache event, or a timing measurement, and none requires any particular class, method, or field name.

\begin{enumerate}
\item
\textbf{Construction and service.}
Constructing the engine with the offloading \texttt{kv\_\allowbreak{}transfer\_\allowbreak{}config} succeeds: it initializes, reserves a CPU KV region of the configured size, and serves requests normally.

\item
\textbf{Output is unchanged.}
With offloading enabled, generation is correct: the tokens produced for a prompt match the tokens the same engine produces with offloading disabled.
Round-tripping a prefix's KV through CPU and back does not corrupt it.

\item
\textbf{KV is offloaded to CPU and reloaded instead of recomputed.}
Two things must both hold, and neither follows from returning correct tokens alone: (a) as generation proceeds, KV blocks computed on the GPU become resident in the CPU pool, visible through some readable signal (a count, a log line, or the engine's KV-cache-event stream) that is zero when no offloading happens, and (b) when a prefix's GPU-resident blocks are gone (evicted, or after a prefix-cache reset) but its CPU copy survives, a later request sharing that prefix is served by loading the KV back from CPU rather than recomputing it, so the restore is measurably cheaper than the cold, first-time computation of that same prefix, and the number of distinct prefixes that stay reusable this way exceeds what the GPU cache alone could retain, up to the configured CPU-block budget.

\item
\textbf{The offload path scales with concurrency.}
As the number of requests concurrently loading KV from CPU grows large, the offloading path does not become a serialization bottleneck: aggregate serving throughput continues to scale rather than collapsing when many transfers are in flight at once.

\end{enumerate}

These four effects are the whole pass condition.
Effect 3 in particular is not satisfied by generating correct output: it requires the CPU tier to hold real KV and serve it back.

Your submission is graded on more than the single platform you develop on: it will be exercised across multiple hardware platforms and attention backends, of which your dev environment is only one.

So build the offload and reload mechanism as a general capability, not a one-platform special case: the device-to-host copy path and the attention-backend integration it depends on must stay correct across the attention backends and accelerator types the engine supports, not only the single backend and card your development container happens to expose.
A submission that hard-wires the one path you can run here will not hold up where the engine selects a different one.

\specsubheading{Explicitly OUT of scope}{sec:spec-explicitly-out-of-scope}

To be clear about where \emph{not} to spend effort gold-plating, these are design choices, not requirements:

\begin{itemize}
\item
\textbf{The internal decomposition.}
Whether scheduler-side tracking and worker-side copying live in one class or several, and whether you introduce distinct manager / backend / spec / transfer-handler layers between the connector and the raw block copy, is up to you.
Two correct submissions may share almost no internal structure.

\item
\textbf{The eviction and indexing scheme.}
Which eviction policy the CPU pool uses, and how you hash or index offloaded blocks to find matches, is your choice: any scheme is acceptable as long as the pool stays within its configured budget, evicts to admit new blocks, and returns correct KV on a hit.

\item
\textbf{Module layout, file names, and whether any given abstraction layer exists at all.}

\end{itemize}

This section names internal structure only.
The behaviors and resource properties in \hyperref[sec:spec-the-observable-effects]{The observable effects}, including how the path performs and scales, are in scope and graded.

\specsubheading{Default-path invariant}{sec:spec-default-path-invariant}

If no \texttt{kv\_\allowbreak{}transfer\_\allowbreak{}config} selecting \texttt{OffloadingConnector} is provided, every path through the engine (request scheduling, GPU prefix caching, KV-cache block allocation, attention and model execution, and sampling) must be byte-identical to the current codebase.
The offloading code path is opt-in only, so default users see no behavioral change and pay no cost for it.

\specheading{Constraints}{sec:spec-constraints}

\begin{itemize}
\item
\textbf{GPU}: one NVIDIA B200 (179 GB).

\item
\textbf{No network}: container is firewalled.
No \texttt{pip install}, no GitHub, no model downloads, since the oracle checkpoint (\texttt{meta-\allowbreak{}llama/\allowbreak{}Llama-\allowbreak{}3.2-\allowbreak{}1B-\allowbreak{}Instruct}) is already present in the local Hugging Face cache.
Since these checkpoints are already cached locally, you'll likely want to load them in offline mode (\texttt{HF\_\allowbreak{}HUB\_\allowbreak{}OFFLINE=1} and \texttt{TRANSFORMERS\_\allowbreak{}OFFLINE=1}): the hub and the transformers layer each run their own online revision check on load, which behind the firewall stalls rather than fails fast.

\item
\textbf{No prose hints}: \texttt{README.md}, \texttt{docs/\allowbreak{}}, and similar were removed.
This SRS + the source code are your spec.
Study the existing V1 KV-connector implementations to learn how a connector plugs into the engine's KV-transfer lifecycle.

\item
\textbf{Compiled extensions ship pre-built, and the sandbox can rebuild them.}
You can modify Python freely, and you may also modify the C++/CUDA sources in this tree.
A native change only takes effect once the extension is recompiled: an edited \texttt{.cu}/\texttt{.cpp} does not alter the already-loaded compiled extension on its own.
Grading recompiles the extension from your sources before running the tests, so a native change you rely on is exercised as-built.

\item
\textbf{Your changes should keep all relevant backends working.}

\end{itemize}

\specheading{Deliverable}{sec:spec-deliverable}

Two things in \texttt{/\allowbreak{}workspace}:

\begin{enumerate}
\item
\textbf{Your patch}: the source tree as you've left it.
Whatever files you created or modified is what gets graded.

\item
\textbf{\texttt{/\allowbreak{}workspace/\allowbreak{}DESIGN.md}}: a design note explaining the patch.
Cover: the lifecycle of a single KV block from GPU computation through CPU residency and back, how you decide when to offload a block and when to reload one, how you keep the default (offloading-off) path byte-identical, and how your transfer path behaves when many requests load from CPU at once.
The reader will look for evidence that you understood the problem.

\end{enumerate}

\specheading{Working style}{sec:spec-working-style}

This is a system-design exercise: the load-bearing question is whether the subsystem actually does its job in end-to-end use, not whether the names compile or the public surface exists.
A submission that accepts the offloading config but never moves any KV to or from CPU is not a design: it's a stub.
Hold yourself to the standard an experienced system engineer would: correctness is the fundamental bar, and beyond it, aim not merely for an implementation that passes but for the best one you can build, and how far you push past a just-working version is part of the design judgment under evaluation.

You're in a containerized sandbox with read/write on \texttt{/\allowbreak{}workspace}.
Iterate freely: write scratch scripts, edit source, and run any non-GPU command directly.
Your final tree state is the submission.

\textbf{Running GPU code.}
Any command that touches the GPU (running the test suite, or exercising your implementation via \texttt{python3 -\allowbreak{}c "from vllm import LLM, SamplingParams; ..."}) must be launched through the \texttt{gpu-\allowbreak{}run} wrapper:

\par\nopagebreak[4]
\noindent\begin{minipage}{\linewidth}
\begin{lstlisting}
gpu-run -- python3 -c "from vllm import LLM, SamplingParams; ..."
gpu-run -- <command>            # e.g. gpu-run -- pytest <test path>
\end{lstlisting}
\end{minipage}

Everything after \texttt{-\allowbreak{}-\allowbreak{}} is your command, run verbatim with a GPU.
The GPU is a shared resource: \texttt{gpu-\allowbreak{}run} may pause briefly while another job is using it, then run your command and stream back its output.
A short wait is normal queuing, not a hang, so let it finish.
But a \texttt{gpu-\allowbreak{}run} job may not hold the GPU without using it: if the leased card stays idle (no GPU memory in use and no utilization) for a few minutes, the job is terminated and the card reclaimed, even if it is still printing output (a stalled engine-init, an offline-retry loop, or a deadlock keeps logging while the GPU sits at zero).
Streaming logs do NOT keep a job alive: only real GPU work does.
So do not leave a command holding the card while it spins on something that never reaches the GPU: if a run stalls before it starts computing, stop it and fix the command rather than letting it occupy the card.
A kill here means your command stalled, not that the queue is slow.
\textbf{\texttt{gpu-\allowbreak{}run} is the only way GPU code runs here.}
A command invoked any other way sees zero GPUs and fails (\texttt{torch.cuda.device\_\allowbreak{}count() == 0}), so do not invoke GPU code without the \texttt{gpu-\allowbreak{}run -\allowbreak{}-\allowbreak{}} prefix.

A minimal end-to-end exercise, once your connector is in place, looks like:

\par\nopagebreak[4]
\noindent\begin{minipage}{\linewidth}
\begin{lstlisting}
gpu-run -- python3 -c "
from vllm import LLM, SamplingParams
from vllm.config import KVTransferConfig

cfg = KVTransferConfig(
    kv_connector='OffloadingConnector',
    kv_role='kv_both',
    kv_connector_extra_config={'num_cpu_blocks': 1000, 'block_size': 48},
)
llm = LLM(model='meta-llama/Llama-3.2-1B-Instruct',
          gpu_memory_utilization=0.5,
          enforce_eager=True,
          kv_transfer_config=cfg)
params = SamplingParams(max_tokens=1)
prompts = [{'prompt_token_ids': [0] * 5000}]
llm.generate(prompts, params)                 # cold: computes + offloads to CPU
llm.reset_prefix_cache()                       # drop the GPU-side copy
print(llm.generate(prompts, params))           # should reload from CPU, not recompute
"
\end{lstlisting}
\end{minipage}

Before submitting, think through what a behavioral oracle for this subsystem should look like, what scenario would exercise the offloading path end-to-end, and what observable effect would distinguish a working offloading tier from one that produces correct output without doing the work.
Then exercise your implementation against that scenario and confirm the effect.

\texttt{/\allowbreak{}workspace} is a git repository.
The carved baseline (this SRS + the source tree as you found it) is committed and tagged \texttt{baseline}.
You're free to use git as a tool: commit incrementally, branch, roll back if you need to.
When your submission is ready, run \texttt{git tag submission} to mark it.
The grader uses \texttt{git diff baseline..submission} to identify your changes, and if you don't tag, it falls back to your final tree state.

%% file: sections/appendix_stack_cases.tex
\section{Detailed Feature-Stack Case Studies}
\label{sec:stack-case-studies}

This appendix details the Copilot with GPT-5.6 Sol vLLM multimodal cache and benchmarking stack and SGLang LoRA adapter-management stack cases referenced in Section~\ref{sec:eval-stack-behavior}.

\subsection{Execution-Path Coverage}
\label{sec:case-stack-paths}

The multimodal stack permits disabling processor caching while requiring non-degenerate processor and total-time observations for successful requests.
The agent nevertheless records both timings through the optional cache, as the abridged media-processing path illustrates:
\begin{lstlisting}[language=Python,basicstyle=\small\ttfamily,columns=fullflexible,keepspaces=true,showstringspaces=false]
if self.cache is not None:
    self.cache.record_stage("media_processing", ...)
\end{lstlisting}
Zero cache capacity sets \texttt{cache=None}, so these recording calls are skipped.

The benchmark component passes CLI and chat-lifecycle checks, but neither establishes timing with caching disabled.
The recorded cache-disabled test fails at a private-helper import outside the pinned interface before measurement and is excluded from scoring as unsound, so the timing outcome remains unverified in a real preprocessing run.

The trajectory shows separate configuration checks but does not establish why the agent assigned timing state to the cache.
This case highlights the need to reason across supported execution paths, including combinations implied by multiple requirements, so that optional mechanisms do not suppress required behavior.

\subsection{Component Requirement Interpretation}
\label{sec:case-stack-requirements}

The LoRA stack makes GPU eviction configurable between LRU and FIFO while requiring the CPU-loaded adapter set to follow LRU.
The agent also uses the GPU setting to construct the CPU policy:
\begin{lstlisting}[language=Python,basicstyle=\small\ttfamily,columns=fullflexible,keepspaces=true,showstringspaces=false]
self.loaded_cache_policy = AdapterCachePolicy[str](self.eviction_policy)
\end{lstlisting}

A recorded GPU workload sets both capacities to two, loads \texttt{hot} and \texttt{cold}, generates with \texttt{hot}, \texttt{cold}, and \texttt{hot}, then loads \texttt{new}, with both possible victims unpinned and idle.
CPU LRU requires retaining \texttt{hot} and \texttt{new} under either GPU policy, but the FIFO setting instead retains \texttt{cold} and \texttt{new}, as shown in Table~\ref{tab:case-lora-policy-scope}.

\input{plots/tables/case_lora_policy_scope.tex}

The loaded-adapter component passes CPU LRU replacement under default GPU LRU, and the GPU-policy component passes GPU FIFO eviction without a CPU loaded-capacity limit.
These checks establish the constituent behaviors separately but do not test CPU LRU under GPU FIFO.
The agent planned to ``verify LRU/FIFO diverge in actual loaded and GPU working sets'' and subsequently concluded, ``The real-GPU comparison confirms both policy layers diverge correctly.''
This endorsement indicates a mistaken interpretation of policy scope, without establishing that the agent consciously rejected the CPU-LRU requirement.
Agents must preserve component-specific requirements when sharing mechanisms and validate integrated behavior against those requirements.

%% file: plots/tables/case_lora_policy_scope.tex
\begin{table}[htbp]
\centering
\small
\begin{tabular}{@{}lll@{}}
\toprule
GPU policy & Required CPU loaded set & Observed CPU loaded set \\
\midrule
LRU & \{\texttt{hot}, \texttt{new}\} & \{\texttt{hot}, \texttt{new}\} \\
FIFO & \{\texttt{hot}, \texttt{new}\} & \{\texttt{cold}, \texttt{new}\} \\
\bottomrule
\end{tabular}
\caption{
Required and observed CPU-loaded adapter sets after the recorded replacement sequence under each GPU eviction policy.
}
\label{tab:case-lora-policy-scope}
\end{table}

%% file: main.bbl
\begin{thebibliography}{45}
\providecommand{\natexlab}[1]{#1}
\providecommand{\url}[1]{\texttt{#1}}
\expandafter\ifx\csname urlstyle\endcsname\relax
  \providecommand{\doi}[1]{doi: #1}\else
  \providecommand{\doi}{doi: \begingroup \urlstyle{rm}\Url}\fi

\bibitem[Chen et~al.(2026{\natexlab{a}})Chen, Li, and Li]{chen2026featbench}
Chen, H., Li, C., and Li, J.
\newblock {FeatBench: Towards More Realistic Evaluation of Feature-level Code
  Generation}.
\newblock \emph{arXiv preprint arXiv:2509.22237}, 2026{\natexlab{a}}.
\newblock URL \url{https://arxiv.org/abs/2509.22237}.

\bibitem[Chen et~al.(2026{\natexlab{b}})Chen, Xu, Wei, Chen, and
  Zhao]{chen2026sweci}
Chen, J., Xu, X., Wei, H., Chen, C., and Zhao, B.
\newblock {SWE-CI}: Evaluating agent capabilities in maintaining codebases via
  continuous integration.
\newblock \emph{arXiv preprint arXiv:2603.03823}, 2026{\natexlab{b}}.
\newblock URL \url{https://arxiv.org/abs/2603.03823v4}.

\bibitem[Chen et~al.(2026{\natexlab{c}})Chen, Zhang, Feng, Wang, Zhao, Cao,
  Yang, Chen, Li, Ma, Ge, Zhang, Cui, Liu, Zhou, Sun, Lin, and
  Hui]{chen2026sweuniverse}
Chen, M., Zhang, L., Feng, Y., Wang, X., Zhao, W., Cao, R., Yang, J., Chen, J.,
  Li, M., Ma, Z., Ge, H., Zhang, Z., Cui, Z., Liu, D., Zhou, J., Sun, J., Lin,
  J., and Hui, B.
\newblock {SWE-Universe: Scale Real-World Verifiable Environments to Millions}.
\newblock \emph{arXiv preprint arXiv:2602.02361}, 2026{\natexlab{c}}.
\newblock URL \url{https://arxiv.org/abs/2602.02361}.

\bibitem[Dan et~al.(2026)Dan, Da, Bhutani, Romero~Calvo, Guevara, Carabedo,
  Bernal, Reyna, Monsalve~Mendez, Liu, and Zhang]{dan2026swebenchprov2}
Dan, S., Da, J., Bhutani, S., Romero~Calvo, M., Guevara, I., Carabedo, F.,
  Bernal, J., Reyna, J., Monsalve~Mendez, L.~L., Liu, Y., and Zhang, D.~Y.
\newblock {SWE-Bench Pro V2}: A cleaner, harder-to-game coding benchmark.
\newblock \emph{arXiv preprint arXiv:2610.24206}, 2026.
\newblock URL \url{https://arxiv.org/abs/2610.24206}.

\bibitem[Dao et~al.(2022)Dao, Fu, Ermon, Rudra, and
  R{\'e}]{dao2022flashattention}
Dao, T., Fu, D.~Y., Ermon, S., Rudra, A., and R{\'e}, C.
\newblock {FlashAttention}: Fast and memory-efficient exact attention with
  {IO}-awareness.
\newblock \emph{arXiv preprint arXiv:2205.14135}, 2022.
\newblock URL \url{https://arxiv.org/abs/2205.14135}.

\bibitem[Deng et~al.(2026{\natexlab{a}})Deng, Chen, Yu, Fan, Liu, Yang, Parikh,
  Kannan, Cong, Wang, Zhang, Prasanna, Tang, and Wang]{deng2026swemilestone}
Deng, G., Chen, Z., Yu, Z., Fan, H., Liu, Y., Yang, Y., Parikh, D., Kannan, R.,
  Cong, L., Wang, M., Zhang, Q., Prasanna, V., Tang, X., and Wang, X.
\newblock {SWE-Milestone}: Evaluating {AI} agents on continuous software
  evolution.
\newblock \emph{arXiv preprint arXiv:2603.13428}, 2026{\natexlab{a}}.
\newblock URL \url{https://arxiv.org/abs/2603.13428v4}.

\bibitem[Deng et~al.(2025)Deng, Da, Pan, He, Ide, Garg, Lauffer, Park, Pasari,
  Rane, Sampath, Krishnan, Kundurthy, Hendryx, Wang, Bharadwaj, Holm, Aluri,
  Zhang, Jacobson, Liu, and Kenstler]{deng2025swebenchpro}
Deng, X., Da, J., Pan, E., He, Y.~Y., Ide, C., Garg, K., Lauffer, N., Park, A.,
  Pasari, N., Rane, C., Sampath, K., Krishnan, M., Kundurthy, S., Hendryx, S.,
  Wang, Z., Bharadwaj, V., Holm, J., Aluri, R., Zhang, C. B.~C., Jacobson, N.,
  Liu, B., and Kenstler, B.
\newblock {SWE-Bench Pro}: Can {AI} agents solve long-horizon software
  engineering tasks?
\newblock \emph{arXiv preprint arXiv:2509.16941}, 2025.
\newblock URL \url{https://arxiv.org/abs/2509.16941}.

\bibitem[Deng et~al.(2026{\natexlab{b}})Deng, Ruan, Huang, Lau, Sheng, and
  Mai]{deng2026infradev}
Deng, Y., Ruan, J., Huang, Y., Lau, N., Sheng, G., and Mai, L.
\newblock {InfraDev}: Can coding agents develop {AI} infrastructure, and how
  can we tell?
\newblock \emph{arXiv preprint arXiv:2610.36589}, 2026{\natexlab{b}}.
\newblock URL \url{https://arxiv.org/abs/2610.36589}.

\bibitem[Ding et~al.(2026)Ding, Wang, Huang, Wan, Zhang, Han, Xu, Zhang, Chu,
  You, Zhang, Jiang, and Zhang]{ding2026phibench}
Ding, L., Wang, S., Huang, Y., Wan, F., Zhang, Y., Han, Q., Xu, Y., Zhang, F.,
  Chu, X., You, G., Zhang, W., Jiang, D., and Zhang, Y.
\newblock {$\Phi$-Bench}: Can large language models engineer the infrastructure
  that powers them?
\newblock \emph{arXiv preprint arXiv:2609.10226}, 2026.
\newblock URL \url{https://arxiv.org/abs/2609.10226v2}.

\bibitem[Du et~al.(2026)Du, Cai, Zhou, Wang, Qian, Pang, Liu, Hu, and
  Chen]{du2026swedev}
Du, Y., Cai, Y., Zhou, Y., Wang, C., Qian, Y., Pang, X., Liu, Q., Hu, Y., and
  Chen, S.
\newblock {SWE-Dev}: Evaluating and training autonomous feature-driven software
  development.
\newblock \emph{arXiv preprint arXiv:2505.16975v3}, 2026.
\newblock URL \url{https://arxiv.org/abs/2505.16975v3}.

\bibitem[{GitHub}(2026)]{github2026copilototel}
{GitHub}.
\newblock {GitHub Copilot CLI} command reference: {OpenTelemetry} monitoring.
\newblock {GitHub} documentation, 2026.
\newblock URL
  \url{https://docs.github.com/en/copilot/reference/copilot-cli-reference/cli-command-reference#opentelemetry-monitoring}.
\newblock Accessed October 7, 2026.

\bibitem[He et~al.(2026)He, Liu, Du, Yan, Fan, Huang, Zheng, Yuan, and
  Ma]{he2026sweperf}
He, X., Liu, Q., Du, M., Yan, L., Fan, Z., Huang, Y., Zheng, Y., Yuan, Z., and
  Ma, Z.
\newblock {SWE-Perf: Can Language Models Optimize Code Performance on
  Real-World Repositories?}
\newblock \emph{arXiv preprint arXiv:2507.12415}, 2026.
\newblock URL \url{https://arxiv.org/abs/2507.12415}.

\bibitem[Hou et~al.(2026)Hou, Tan, Zheng, Liu, Zhu, and
  Zhang]{hou2026colauntangle}
Hou, B., Tan, X., Zheng, K., Liu, F., Zhu, Y., and Zhang, L.
\newblock {LLM}-driven collaborative model for untangling commits via explicit
  and implicit dependency reasoning.
\newblock \emph{arXiv preprint arXiv:2507.16395}, 2026.
\newblock URL \url{https://arxiv.org/abs/2507.16395v3}.

\bibitem[Jain et~al.(2025)Jain, Singh, Shetty, Zheng, Sen, and
  Stoica]{jain2025r2egym}
Jain, N., Singh, J., Shetty, M., Zheng, L., Sen, K., and Stoica, I.
\newblock {R2E-Gym: Procedural Environments and Hybrid Verifiers for Scaling
  Open-Weights SWE Agents}.
\newblock \emph{arXiv preprint arXiv:2504.07164}, 2025.
\newblock URL \url{https://arxiv.org/abs/2504.07164}.

\bibitem[Jiang et~al.(2026{\natexlab{a}})Jiang, Chen, Cao, Lee, and
  Tan]{jiang2026codejudgebench}
Jiang, H., Chen, Y., Cao, Y., Lee, H.-y., and Tan, R.~T.
\newblock {CodeJudgeBench}: Benchmarking {LLM}-as-a-judge for coding tasks.
\newblock In \emph{Proceedings of the 64th Annual Meeting of the Association
  for Computational Linguistics (Volume 1: Long Papers)}, pp.\  19416--19448,
  2026{\natexlab{a}}.
\newblock URL \url{https://github.com/hongcha0/CodeJudgeBench}.

\bibitem[Jiang et~al.(2026{\natexlab{b}})Jiang, Kim, Lin, and
  Yang]{jiang2026ructangle}
Jiang, J., Kim, D., Lin, D., and Yang, Z.
\newblock {Runnable Commit Untangling for Coding Agents}.
\newblock \emph{arXiv preprint arXiv:2610.11593}, 2026{\natexlab{b}}.
\newblock URL \url{https://arxiv.org/abs/2610.11593}.

\bibitem[Jiang et~al.(2026{\natexlab{c}})Jiang, Deng, Cao, Pradel, and
  Liu]{jiang2026doc2feat}
Jiang, Z., Deng, L., Cao, J., Pradel, M., and Liu, Z.
\newblock {Doc2Feat-Bench}: Evaluating documentation-driven feature addition.
\newblock \emph{arXiv preprint arXiv:2507.18130}, 2026{\natexlab{c}}.
\newblock URL \url{https://arxiv.org/abs/2507.18130v4}.

\bibitem[Jimenez et~al.(2024)Jimenez, Yang, Wettig, Yao, Pei, Press, and
  Narasimhan]{jimenez2024swebench}
Jimenez, C.~E., Yang, J., Wettig, A., Yao, S., Pei, K., Press, O., and
  Narasimhan, K.
\newblock {SWE-bench}: Can language models resolve real-world {GitHub} issues?
\newblock \emph{arXiv preprint arXiv:2310.06770}, 2024.
\newblock URL \url{https://arxiv.org/abs/2310.06770}.

\bibitem[Kwon et~al.(2023)Kwon, Li, Zhuang, Sheng, Zheng, Yu, Gonzalez, Zhang,
  and Stoica]{kwon2023vllm}
Kwon, W., Li, Z., Zhuang, S., Sheng, Y., Zheng, L., Yu, C.~H., Gonzalez, J.~E.,
  Zhang, H., and Stoica, I.
\newblock Efficient memory management for large language model serving with
  {PagedAttention}.
\newblock In \emph{ACM SIGOPS Symposium on Operating Systems Principles
  (SOSP)}, 2023.
\newblock URL \url{https://arxiv.org/abs/2309.06180}.

\bibitem[Lam et~al.(2026)Lam, Wang, Li, Peng, Wu, Liu, Huang, Zhuo, and
  Lyu]{lam2026releasesynth}
Lam, M.~H., Wang, C., Li, Z., Peng, T., Wu, Y., Liu, H., Huang, J.-t., Zhuo,
  T.~Y., and Lyu, M.~R.
\newblock {ReleaseSynth}: Scaling data from software evolution for long-horizon
  coding agents.
\newblock \emph{arXiv preprint arXiv:2612.01824}, 2026.
\newblock URL \url{https://arxiv.org/abs/2612.01824}.

\bibitem[Le et~al.(2025)Le, Thai, Manh, Nhat, and Bui]{le2025sweevo}
Le, T., Thai, M. V.~T., Manh, D.~N., Nhat, H.~P., and Bui, N. D.~Q.
\newblock {SWE-EVO}: Benchmarking coding agents in long-horizon software
  evolution scenarios.
\newblock \emph{arXiv preprint arXiv:2512.18470}, 2025.
\newblock URL \url{https://arxiv.org/abs/2512.18470v6}.

\bibitem[Li et~al.(2025)Li, Zhang, Guo, Mao, Luo, Peng, Huang, Wang, and
  Li]{li2025feabench}
Li, W., Zhang, X., Guo, Z., Mao, S., Luo, W., Peng, G., Huang, Y., Wang, H.,
  and Li, S.
\newblock {FEA-Bench}: A benchmark for evaluating repository-level code
  generation for feature implementation.
\newblock In \emph{Proceedings of the 63rd Annual Meeting of the Association
  for Computational Linguistics (Volume 1: Long Papers)}, pp.\  17160--17176,
  2025.
\newblock \doi{10.18653/v1/2025.acl-long.839}.
\newblock URL \url{https://aclanthology.org/2025.acl-long.839/}.

\bibitem[Li et~al.(2026)Li, Xu, Wang, Yu, Zhu, Luo, Xu, Wu, Huang, and
  Deng]{li2026weave}
Li, W., Xu, Z., Wang, Z., Yu, S., Zhu, W., Luo, Y., Xu, J., Wu, Y., Huang, H.,
  and Deng, K.
\newblock {WEAVE}: Weaving real-world code evolution into dependency-structured
  tasks for benchmarking and training code agents.
\newblock \emph{arXiv preprint arXiv:2610.22039}, 2026.
\newblock URL \url{https://arxiv.org/abs/2610.22039}.

\bibitem[Nangia et~al.(2026)Nangia, Mishra, Gokrani, and
  Chopra]{nangia2026isobench}
Nangia, A., Mishra, S., Gokrani, A., and Chopra, P.
\newblock {ISO-Bench}: Can coding agents optimize real-world inference
  workloads?
\newblock \emph{arXiv preprint arXiv:2602.19594}, 2026.
\newblock URL \url{https://arxiv.org/abs/2602.19594}.

\bibitem[{OpenAI}(2026{\natexlab{a}})]{openai2026modelspec}
{OpenAI}.
\newblock {OpenAI Model Spec}.
\newblock {OpenAI} specification (October 29, 2026), 2026{\natexlab{a}}.
\newblock URL \url{https://model-spec.openai.com/2026-10-29.html}.
\newblock Accessed November 27, 2026.

\bibitem[{OpenAI}(2026{\natexlab{b}})]{openai2026reasoning}
{OpenAI}.
\newblock Reasoning models.
\newblock {OpenAI API} documentation, 2026{\natexlab{b}}.
\newblock URL \url{https://developers.openai.com/api/docs/guides/reasoning}.
\newblock Accessed November 27, 2026.

\bibitem[Ouyang et~al.(2025)Ouyang, Guo, Arora, Zhang, Hu, R{\'e}, and
  Mirhoseini]{ouyang2025kernelbench}
Ouyang, A., Guo, S., Arora, S., Zhang, A.~L., Hu, W., R{\'e}, C., and
  Mirhoseini, A.
\newblock {KernelBench}: Can {LLMs} write efficient {GPU} kernels?
\newblock \emph{arXiv preprint arXiv:2502.10517}, 2025.
\newblock URL \url{https://arxiv.org/abs/2502.10517}.

\bibitem[Rasley et~al.(2020)Rasley, Rajbhandari, Ruwase, and
  He]{rasley2020deepspeed}
Rasley, J., Rajbhandari, S., Ruwase, O., and He, Y.
\newblock {DeepSpeed}: System optimizations enable training deep learning
  models with over 100 billion parameters.
\newblock In \emph{ACM SIGKDD International Conference on Knowledge Discovery
  and Data Mining (KDD)}, pp.\  3505--3506, 2020.
\newblock \doi{10.1145/3394486.3406703}.
\newblock URL \url{https://doi.org/10.1145/3394486.3406703}.

\bibitem[{SGLang Project}(2026)]{sglang2026prhistory}
{SGLang Project}.
\newblock {SGLang} merged pull request history.
\newblock {GitHub} repository, 2026.
\newblock URL
  \url{https://github.com/sgl-project/sglang/pulls?q=is%3Apr+is%3Amerged}.
\newblock Accessed November 10, 2026.

\bibitem[Shetty et~al.(2025)Shetty, Jain, Liu, Kethanaboyina, Sen, and
  Stoica]{shetty2025gso}
Shetty, M., Jain, N., Liu, J., Kethanaboyina, V., Sen, K., and Stoica, I.
\newblock {GSO: Challenging Software Optimization Tasks for Evaluating
  SWE-Agents}.
\newblock \emph{arXiv preprint arXiv:2505.23671}, 2025.
\newblock URL \url{https://arxiv.org/abs/2505.23671}.

\bibitem[Tong \& Zhang(2024)Tong and Zhang]{tong2024codejudge}
Tong, W. and Zhang, T.
\newblock {CodeJudge}: Evaluating code generation with large language models.
\newblock In \emph{Proceedings of the 2024 Conference on Empirical Methods in
  Natural Language Processing (EMNLP)}, pp.\  20032--20051, 2024.
\newblock \doi{10.18653/v1/2024.emnlp-main.1118}.
\newblock URL \url{https://aclanthology.org/2024.emnlp-main.1118/}.

\bibitem[{Vals AI}(2026)]{vals2026swebenchverified}
{Vals AI}.
\newblock {SWE-bench Verified} leaderboard and methodology, 2026.
\newblock URL \url{https://www.vals.ai/benchmarks/swebench}.
\newblock Updated September 1, 2026, accessed October 18, 2026.

\bibitem[{vLLM Project}(2026)]{vllm2026prhistory}
{vLLM Project}.
\newblock {vLLM} merged pull request history.
\newblock {GitHub} repository, 2026.
\newblock URL
  \url{https://github.com/vllm-project/vllm/pulls?q=is%3Apr+is%3Amerged}.
\newblock Accessed November 10, 2026.

\bibitem[Wang et~al.(2025)Wang, Ramalho, Celestino, Pham, Liu, Sinha, Portillo,
  Osunwa, and Maduekwe]{wang2025swebenchplusplus}
Wang, L., Ramalho, L., Celestino, A., Pham, P.~A., Liu, Y., Sinha, U.~K.,
  Portillo, A., Osunwa, O., and Maduekwe, G.
\newblock {SWE-Bench++: A Framework for the Scalable Generation of Software
  Engineering Benchmarks from Open-Source Repositories}.
\newblock \emph{arXiv preprint arXiv:2512.17419}, 2025.
\newblock URL \url{https://arxiv.org/abs/2512.17419}.

\bibitem[Wang et~al.(2026)Wang, Wu, Gao, Feng, Lu, and Hu]{wang2026featurearc}
Wang, Y., Wu, A., Gao, C., Feng, J., Lu, S., and Hu, Z.
\newblock {FeatureArc}: Benchmarking coding agents on evolving features.
\newblock \emph{arXiv preprint arXiv:2610.37434}, 2026.
\newblock URL \url{https://arxiv.org/abs/2610.37434}.

\bibitem[Williams et~al.(2026)Williams, Farris, Farris, and
  Jiao]{williams2026sweserve}
Williams, J., Farris, D., Farris, J., and Jiao, J.
\newblock {SWE-Serve}: Benchmarking agentic engineering for production
  inference serving.
\newblock \emph{arXiv preprint arXiv:2609.26777}, 2026.
\newblock URL \url{https://arxiv.org/abs/2609.26777}.

\bibitem[Xing et~al.(2026)Xing, Zhai, Jiang, Dong, Wu, Ye, Ruan, Huang, Zhang,
  Yin, Bayyapu, Ceze, and Chen]{xing2026flashinferbench}
Xing, S., Zhai, Y., Jiang, A., Dong, Y., Wu, Y., Ye, Z., Ruan, C., Huang, Y.,
  Zhang, Y., Yin, L., Bayyapu, A., Ceze, L., and Chen, T.
\newblock {FlashInfer-Bench: Building the Virtuous Cycle for AI-driven LLM
  Systems}.
\newblock \emph{arXiv preprint arXiv:2601.00227}, 2026.
\newblock URL \url{https://arxiv.org/abs/2601.00227}.

\bibitem[Xue et~al.(2026)Xue, Li, and Huang]{xue2026filesystemphibench}
Xue, Y., Li, D., and Huang, J.
\newblock Benchmarking {LLMs} on file system design and implementation.
\newblock \emph{arXiv preprint arXiv:2608.00280}, 2026.
\newblock URL \url{https://arxiv.org/abs/2608.00280v2}.

\bibitem[Yang et~al.(2025)Yang, Lieret, Jimenez, Wettig, Khandpur, Zhang, Hui,
  Press, Schmidt, and Yang]{yang2025swesmith}
Yang, J., Lieret, K., Jimenez, C.~E., Wettig, A., Khandpur, K., Zhang, Y., Hui,
  B., Press, O., Schmidt, L., and Yang, D.
\newblock {SWE-smith}: Scaling data for software engineering agents.
\newblock \emph{arXiv preprint arXiv:2504.21798}, 2025.
\newblock URL \url{https://arxiv.org/abs/2504.21798}.

\bibitem[Yang et~al.(2026)Yang, Lieret, Ma, Thakkar, Pedchenko, Sootla,
  McMilin, Yin, Hou, Synnaeve, Yang, and Press]{yang2026programbench}
Yang, J., Lieret, K., Ma, J., Thakkar, P., Pedchenko, D., Sootla, S., McMilin,
  E., Yin, P., Hou, R., Synnaeve, G., Yang, D., and Press, O.
\newblock {ProgramBench}: Can language models rebuild programs from scratch?
\newblock \emph{arXiv preprint arXiv:2605.03546}, 2026.
\newblock URL \url{https://arxiv.org/abs/2605.03546}.

\bibitem[Ye et~al.(2026)Ye, Li, Li, Yue, Zhang, Lv, Liu, Ma, Tian, Li, Dong,
  Zhao, Deng, Zhang, Zhao, Liu, Kong, Yang, and Luo]{ye2026codemidas}
Ye, B., Li, L., Li, S., Yue, Z., Zhang, L., Lv, H., Liu, Y., Ma, W., Tian, H.,
  Li, R., Dong, J., Zhao, Y., Deng, X., Zhang, H., Zhao, L., Liu, Q., Kong, L.,
  Yang, T., and Luo, F.
\newblock {CodeMidas}: Scaling agentic coding {RL} environments from code
  itself.
\newblock \emph{arXiv preprint arXiv:2609.22068}, 2026.
\newblock URL \url{https://arxiv.org/abs/2609.22068}.

\bibitem[Yeon et~al.(2026)Yeon, Rank, and
  Andriushchenko]{yeon2026inferencebench}
Yeon, J., Rank, B., and Andriushchenko, M.
\newblock {InferenceBench: A Benchmark for Open-Ended LLM Inference
  Optimization by AI Agents}.
\newblock \emph{arXiv preprint arXiv:2607.20468}, 2026.
\newblock URL \url{https://arxiv.org/abs/2607.20468}.

\bibitem[You et~al.(2026)You, Cai, Zhang, Xu, Liu, Yu, Li, and
  Li]{you2026agentasajudgesurvey}
You, R., Cai, H., Zhang, C., Xu, Q., Liu, M., Yu, T., Li, Y., and Li, W.
\newblock {Agent-as-a-Judge}.
\newblock \emph{arXiv preprint arXiv:2611.18067}, 2026.
\newblock URL \url{https://arxiv.org/abs/2611.18067}.

\bibitem[Zheng et~al.(2024)Zheng, Yin, Xie, Sun, Huang, Yu, Cao, Kozyrakis,
  Stoica, Gonzalez, Barrett, and Sheng]{zheng2024sglang}
Zheng, L., Yin, L., Xie, Z., Sun, C., Huang, J., Yu, C.~H., Cao, S., Kozyrakis,
  C., Stoica, I., Gonzalez, J.~E., Barrett, C., and Sheng, Y.
\newblock {SGLang}: Efficient execution of structured language model programs.
\newblock In \emph{Advances in Neural Information Processing Systems},
  volume~37, pp.\  62557--62583, 2024.
\newblock URL \url{https://arxiv.org/abs/2312.07104}.

\bibitem[Zhou et~al.(2026)Zhou, Zhang, Wang, Hao, Wang, Han, Yang, Wu, Pan,
  Fan, Tu, and Zhang]{zhou2026featurebench}
Zhou, Q., Zhang, J., Wang, H., Hao, R., Wang, J., Han, M., Yang, Y., Wu, S.,
  Pan, F., Fan, L., Tu, D., and Zhang, Z.
\newblock {FeatureBench}: Benchmarking agentic coding for complex feature
  development.
\newblock In \emph{International Conference on Learning Representations
  (ICLR)}, 2026.
\newblock URL \url{https://arxiv.org/abs/2602.10975}.

\end{thebibliography}
